\pdfoutput=1

\documentclass[10pt,twocolumn,letterpaper]{article}

\usepackage[pagenumbers]{cvpr} %

\usepackage{iftex}
\ifPDFTeX\else\usepackage[T1]{fontenc}\fi

\newcommand{\todo}[1]{{\color{red}#1}}

\definecolor{arxnew}{HTML}{7A28CB}
\definecolor{arxmoved}{HTML}{B35C00}

\newif\ifonestep
\onesteptrue

\usepackage{tikz}
\usetikzlibrary{arrows.meta,calc,decorations.pathreplacing}
\usepackage{pgfplots}
\pgfplotsset{compat=1.17}

\newcommand{\ours}{\textsc{PACE-GRPO}\xspace}
\newcommand{\ourmodel}{\textsc{PACE-GRPO}\xspace}

\usepackage[most]{tcolorbox}
\usepackage{algorithm}
\usepackage{algpseudocode}

\definecolor{cvprblue}{rgb}{0.21,0.49,0.74}
\usepackage[pagebackref,breaklinks,colorlinks,allcolors=cvprblue]{hyperref}

\def\confName{CVPR}
\def\confYear{2027}

\title{%

Rethinking Exploration in Online RL with Diffusion-Based Robot Policies

}

\author{Zeeshan Khan$^{*}$ \qquad Javier Alejandro Lopetegui Gonzalez$^{*}$ \qquad Paul Pacaud\\
Shizhe Chen \qquad Cordelia Schmid\\[3pt]
Inria, \'Ecole normale sup\'erieure, CNRS, PSL Research University\\[3pt]
{\small\url{https://zeeshank95.github.io/pacegrpo/}}\\[1pt]
{\small $^{*}$Equal contribution}
}

\begin{document}
\twocolumn[{%
  \renewcommand\twocolumn[1][]{#1}%
  \maketitle
  \begin{center}
      \vspace{-1.2em}
      \begin{minipage}[t]{0.30\textwidth}
          \vspace{0pt}\centering
          \includegraphics[width=\linewidth]{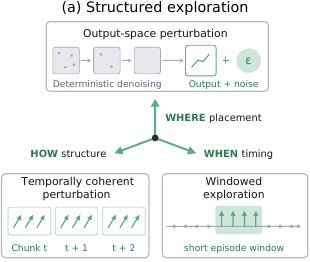}%
      \end{minipage}\hfill
      \begin{minipage}[t]{0.40\textwidth}
          \vspace{0pt}\centering
          \includegraphics[width=\linewidth]{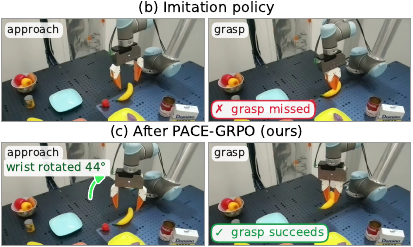}%
      \end{minipage}\hfill
      \begin{minipage}[t]{0.285\textwidth}
          \vspace{0pt}\centering
          \includegraphics[width=\linewidth]{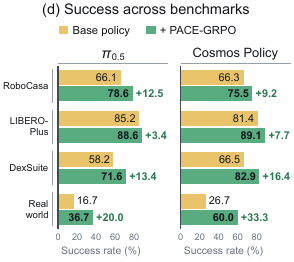}%
      \end{minipage}
      \captionsetup{type=figure}
      \captionof{figure}{\textbf{\ours improves generalist robot policies with sparse rewards.}
      (a) \ours explores in a structured way: perturbations are added to the denoised output of the policy (where), kept coherent across
  consecutive action chunks (how) and confined to a short window of the episode (when).
      (b, c) On a real UR5 and the same object layout, the imitation policy approaches the banana in a wrong pose and misses the
  grasp (b); the same policy fine-tuned with \ours in a digital twin of the scene corrects the behavior and
  succeeds (c).
(d) Average success rate of Cosmos Policy (right) and $\pi_{0.5}$ (left) before and after \ours training, with one multi-task policy per benchmark: RoboCasa ($24$ tasks), LIBERO-Plus ($40$ tasks), DexSuite ($9$ Allegro-hand tasks) and real UR5 robot ($3$ tasks) .}

      \label{fig:teaser}
  \end{center}%
  }]
\begin{abstract}

Reinforcement learning (RL) offers a promising approach to post-training diffusion-based generalist robot policies through interaction.
However, exploration spans a high-dimensional space across denoising steps, action chunks, and task episodes, making useful behavioral variations difficult to discover.
Guided by an inference-time study of pretrained policies, we propose \ourmodel (Persistent Action perturbations for Concentrated Exploration), a GRPO-based framework that structures exploration along three dimensions. Output-space perturbation injects noise into the final action output while keeping denoising deterministic. Temporally coherent perturbation applies one action offset to all the actions of a chunk and carries it over to the following chunks. Windowed exploration confines perturbations to a short interval within each episode.
We evaluate \ourmodel with both a world action model and a vision-language-action model.
It outperforms state-of-the-art methods across three simulation benchmarks (RoboCasa, LIBERO-Plus, and DexSuite) and on a real robot, with evaluations spanning grippers and dexterous hands. Ablations show contributions from each exploration component. Compared with prior RL methods, \ourmodel achieves larger gains over imitation learning baselines.

\end{abstract}
    
\section{Introduction}
\label{sec:intro}

Generalist robot policies, including vision-language-action models (VLAs)~\cite{kim2024openvla,black2024pi0,pi2025pi05,nvidia2025gr00tn1} and world action models (WAMs)~\cite{kim2026cosmospolicy,ye2026dreamzero}, have acquired diverse manipulation skills through behavior cloning.
They typically use diffusion~\cite{ho2020ddpm,chi2023diffusionpolicy} or flow matching~\cite{lipman2023flow,black2024pi0} to generate continuous action chunks by iteratively transforming noise into actions. However, demonstration datasets~\cite{oxe2024,khazatsky2024droid,walke2023bridgedata} provide limited coverage of the states encountered when execution deviates from expert behavior, and such deviations can compound over long horizons~\cite{ross2011dagger}.
Therefore, recent works explore reinforcement learning (RL) for post-training robot policies, enabling them to improve through interaction guided by task success~\cite{ren2024dppo,chen2025pirl,zang2026rlinfvla}.

Applying RL to diffusion- or flow-based policies is challenging, because their iterative generation process does not directly provide action log-likelihoods for policy updates.
DPPO~\cite{ren2024dppo} and $\pi_{\mathrm{RL}}$~\cite{chen2025pirl} address this by formulating action generation as stochastic denoising transitions with tractable likelihoods, enabling policy-gradient optimization.
Inspired by the strong performance of group relative policy optimization (GRPO)~\cite{shao2024deepseekmath} in language and image generation~\cite{liu2025flowgrpo}, more recent work applies Flow-GRPO and shows promising gains in robot learning~\cite{cao2026z1,li2026simplevlarl,zang2026rlinfvla}.
However, beyond tractable likelihood computation, effective RL also requires exploration that produces useful behavioral variation.

For diffusion- and flow-based policies, exploration spans three levels: the denoising process, the action chunk, and the task episode. Each episode contains many policy decisions, each decision generates a chunk of actions, and each chunk is produced through multiple denoising steps. Introducing independent perturbations across these levels creates a high-dimensional exploration space, yet these perturbations can have markedly different effects on the executed behavior and task outcome. This makes exploration challenging particularly under sparse rewards, where a single success or failure signal provides limited guidance for discovering useful variations.

To understand how exploration at the three levels affects task performance, we first investigate inference-time scaling of a pretrained robot policy  (\Cref{sec:preliminary}) and identify design choices that produce effective behavioral variation, as illustrated in \Cref{fig:teaser}.
Building on these insights, we introduce \ourmodel, Persistent Action perturbations for Concentrated Exploration, for online RL based on GRPO.
\ourmodel combines three complementary components:
i) \emph{output-space perturbation} keeps denoising deterministic and injects noise directly into the final action output, avoiding attenuation by subsequent denoising steps;
ii) \emph{temporally coherent perturbation} shares one offset per action dimension within and across consecutive action chunks, reducing exploration dimensionality while maintaining a consistent perturbation direction;
and iii) \emph{windowed exploration} confines perturbations to a short interval within each episode, with its placement guided by task-specific priors.
These components structure where, how, and when exploration occurs to support effective policy improvement from sparse feedback.

We evaluate \ourmodel with two generalist policies, the WAM Cosmos Policy~\cite{kim2026cosmospolicy} and the VLA $\pi_{0.5}$~\cite{pi2025pi05}, on RoboCasa~\cite{nasiriany2024robocasa}, LIBERO-Plus~\cite{fei2025liberoplus}, DexSuite~\cite{houssaini2026dexsuite} and a real UR5 robot.
We show that \ourmodel significantly outperforms recent RL post-training methods such as Flow-GRPO~\cite{liu2025flowgrpo}, DSRL~\cite{wagenmaker2025dsrl} and $\pi_{RL}$~\cite{chen2025pirl}.
Ablations with both policies confirm that all three exploration components contribute to performance.
On all $24$ RoboCasa tasks, jointly training a single policy increases mean success rate from $66.3\%$ to $75.5\%$ for Cosmos Policy and from $66.1\%$ to $78.6\%$ for $\pi_{0.5}$.
On LIBERO-Plus, training jointly on all $40$ tasks, raises success from $81.4\%$ to $89.1\%$ and from $85.2\%$ to $88.6\%$, respectively. On the 9 Allegro-hand tasks from the DexSuite benchmark, \ourmodel improves the base policies by $16.4$ and $13.4$ percentage points respectively.
For real-world evaluation, both policies undergo supervised fine-tuning on real demonstrations followed by RL in a digital twin, using a real-to-sim-to-real pipeline.
The resulting Cosmos Policy improves mean success rate over three tasks from $26.7\%$ to $60.0\%$, and $\pi_{0.5}$ from 16.7\% to 36.7\%, demonstrating transfer of the RL gains to real-world execution.

Our contributions are summarized as follows:
\begin{itemize}
    \item We study three exploration axes for diffusion-based robot policies: how perturbation placement, structure, and timing affect task success.
    \item We propose \ourmodel, which combines output-space perturbation, temporally coherent perturbation, and windowed exploration for effective online RL of diffusion-based robot policies.
    \item \ourmodel outperforms state-of-the-art methods on three simulation benchmarks and on a real robot, showing strong improvements over imitation learning policies.
\end{itemize}

\section{Related Work}
\label{sec:related}

\noindent\textbf{RL post-training of generalist robot policies.}
Reinforcement learning enables pretrained robot policies to improve through interaction. Some approaches preserve the pretrained policy and learn an additional controller: residual methods~\cite{ankile2024resip,yuan2024policydecorator} learn action corrections, while DSRL~\cite{wagenmaker2025dsrl} steers the policy's initial noise.
Others update the policy itself through value-based fine-tuning~\cite{chen2025conrft} or on-policy optimization~\cite{lu2025vlarl,tan2025ript}. For diffusion- and flow-based policies, stochastic denoising transitions enable policy-gradient updates~\cite{ren2024dppo,chen2025pirl}. Many of these methods train a critic together with the policy, as in PPO~\cite{ren2024dppo,chen2025pirl} or SAC~\cite{wagenmaker2025dsrl}, but an accurate critic can be hard to learn from sparse task-success rewards; critic-free alternatives instead compare rollouts within a group that start from the same state~\cite{tan2025ript,zang2026rlinfvla,cao2026z1}.
WAM post-training can also target predictive representations: Dyn-VPP~\cite{ge2026vampo} optimizes visual dynamics using expert-latent rewards, while WAM-RL~\cite{qian2026wamrl} combines action-model reinforcement learning with online world-model adaptation. HALO-WA~\cite{ye2026halowa} instead learns an actor-critic adapter that uses WAM latent features and action priors to refine action chunks. 
Our work focuses on updating action generation in generalist WAMs and VLAs using sparse task-success reward, with structured exploration for joint multi-task training.

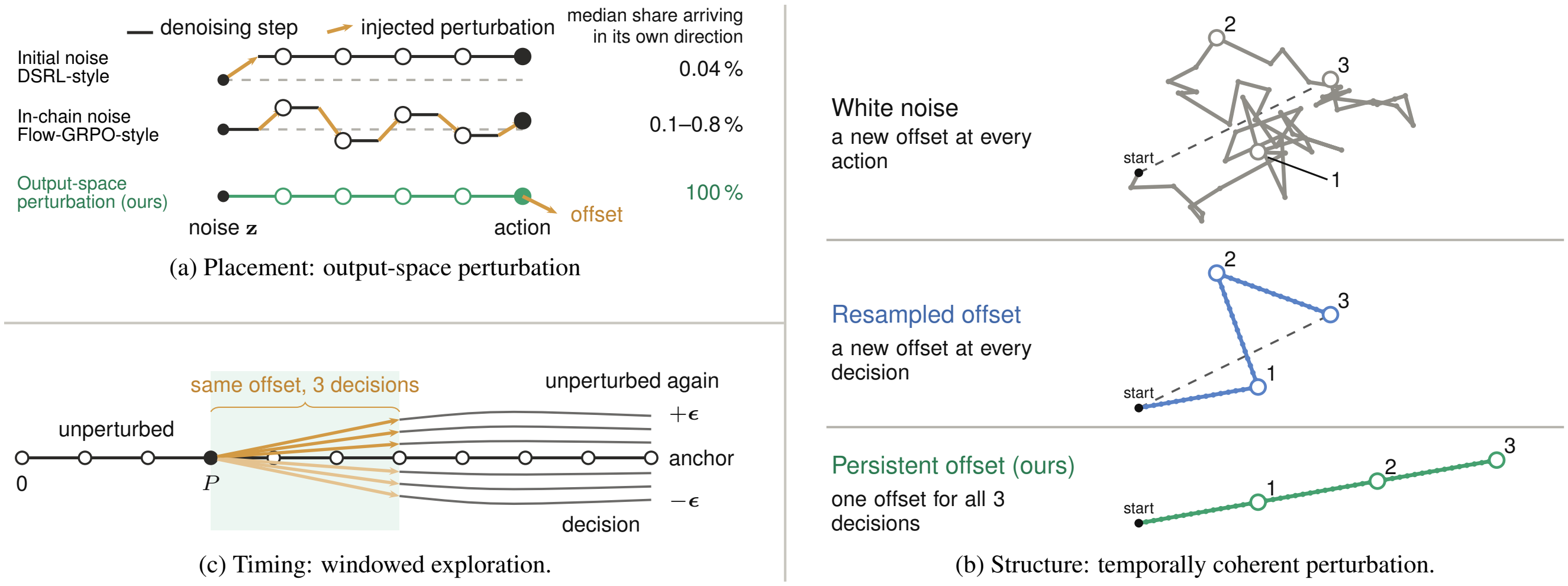
\begin{figure*}[t]
  \centering
  \def\methodpad{12pt}\def\methodscale{0.97}%
  \newsavebox{\methodboxa}\newsavebox{\methodboxb}\newsavebox{\methodboxc}%
  \sbox{\methodboxa}{\scalebox{\methodscale}{\definecolor{tzAmber}{HTML}{D29A45}%
\definecolor{tzTeal}{HTML}{45A06F}%
\definecolor{tzBlue}{HTML}{5A82C6}%
\definecolor{tzWNoise}{HTML}{8F8D87}%
\definecolor{tzGray}{HTML}{1F1E1C}%
\definecolor{tzInk}{HTML}{111111}%
\definecolor{tzTealT}{HTML}{2B7A51}%
\definecolor{tzBlueT}{HTML}{4067A8}%
\definecolor{tzAmberT}{HTML}{BE8432}%
\definecolor{tzLine}{HTML}{2B2A28}%
\definecolor{tzRule}{HTML}{B3B1AA}%
\definecolor{tzBad}{HTML}{C8322B}%
\definecolor{tzGood}{HTML}{1E8A3C}%
\begin{tikzpicture}[x=1cm, y=1cm, font=\sffamily\scriptsize,%
  nz/.style={-{Stealth[length=3.36pt]}, tzAmber, line width=1.20pt},%
  det/.style={tzLine, line width=0.98pt},%
  ref/.style={tzRule, dashed, line width=0.75pt},%
  dot/.style={circle, fill=white, draw=tzLine, line width=0.68pt, inner sep=0, minimum size=5.04pt}]%

\def\xa{2.50}\def\xb{3.19}\def\xc{3.88}\def\xd{4.57}\def\xe{5.26}\def\xf{5.95}
\node[anchor=east, font=\sffamily\scriptsize, text=tzInk] at (6.45,4.98) {\tikz{\draw[det](0,0)--(0.3,0);} denoising step \quad \tikz{\draw[nz](0,0)--(0.3,0.08);} injected perturbation};
\node[anchor=west, align=left, font=\sffamily\fontsize{6}{7}\selectfont] at (0,4.52) {Initial noise\\[-1pt]DSRL-style};
\draw[ref] (\xa,4.39) -- (\xf,4.39);
\draw[nz] (\xa,4.39) -- (\xa+0.40,4.66);
\draw[det] (\xa+0.40,4.66) -- (\xf,4.66);
\foreach \x in {\xb,\xc,\xd,\xe} \node[dot] at (\x,4.66) {};
\node[dot, fill=tzLine] at (\xf,4.66) {};
\fill[tzLine] (\xa,4.39) circle (1.92pt);
\node[anchor=west, align=left, font=\sffamily\fontsize{6}{7}\selectfont] at (0,3.85) {In-chain noise\\[-1pt]Flow-GRPO-style};
\draw[ref] (\xa,3.82) -- (\xf,3.82);
\draw[det] (\xa,3.82) -- (\xb-0.28,3.82);
\draw[nz] (\xb-0.28,3.82) -- (\xb,4.07);
\draw[det] (\xb,4.07) -- (\xc-0.28,4.07);
\draw[nz] (\xc-0.28,4.07) -- (\xc,3.69);
\draw[det] (\xc,3.69) -- (\xd-0.28,3.69);
\draw[nz] (\xd-0.28,3.69) -- (\xd,3.99);
\draw[det] (\xd,3.99) -- (\xe-0.28,3.99);
\draw[nz] (\xe-0.28,3.99) -- (\xe,3.75);
\draw[det] (\xe,3.75) -- (\xf-0.28,3.75);
\draw[nz] (\xf-0.28,3.75) -- (\xf,3.92);
\fill[tzLine] (\xa,3.82) circle (1.92pt);
\node[dot] at (\xb,4.07) {};\node[dot] at (\xc,3.69) {};\node[dot] at (\xd,3.99) {};\node[dot] at (\xe,3.75) {};
\node[dot, fill=tzLine] at (\xf,3.92) {};
\node[anchor=west, align=left, font=\sffamily\fontsize{6}{7}\selectfont, text=tzTealT] at (0,3.08) {Output-space\\[-1pt]perturbation (ours)};
  \draw[det, tzTeal] (\xa,3.05) -- (\xf,3.05);
  \foreach \x in {\xb,\xc,\xd,\xe} \node[dot, draw=tzTeal] at (\x,3.05) {};
\fill[tzLine] (\xa,3.05) circle (1.92pt);
\node[dot, fill=tzTeal, draw=tzTeal] at (\xf,3.05) {};
\draw[nz] (\xf,3.05) -- (\xf+0.40,2.85);
\node[anchor=west, font=\sffamily\scriptsize, text=tzAmberT] at (\xf+0.43,2.85) {offset};
\node[font=\sffamily\scriptsize, text=tzInk] at (\xa,2.70) {noise $\mathbf{z}$};
\node[font=\sffamily\scriptsize, text=tzInk] at (\xf,2.70) {action};

\node[anchor=east, align=right, font=\sffamily\fontsize{6}{7}\selectfont, text=tzInk, inner sep=0] at (8.50,5.02) {median share arriving\\in its own direction};
\node[anchor=east, font=\sffamily\scriptsize, text=tzInk, inner sep=0] at (8.50,4.52) {0.04\,\%};
\node[anchor=east, font=\sffamily\scriptsize, text=tzInk, inner sep=0] at (8.50,3.88) {0.1--0.8\,\%};
\node[anchor=east, font=\sffamily\scriptsize, text=tzTealT, inner sep=0] at (8.50,3.10) {100\,\%};

\end{tikzpicture}%
}}%
  \sbox{\methodboxb}{\scalebox{\methodscale}{\definecolor{tzAmber}{HTML}{D29A45}%
\definecolor{tzTeal}{HTML}{45A06F}%
\definecolor{tzBlue}{HTML}{5A82C6}%
\definecolor{tzWNoise}{HTML}{8F8D87}%
\definecolor{tzGray}{HTML}{1F1E1C}%
\definecolor{tzInk}{HTML}{111111}%
\definecolor{tzTealT}{HTML}{2B7A51}%
\definecolor{tzBlueT}{HTML}{4067A8}%
\definecolor{tzAmberT}{HTML}{BE8432}%
\definecolor{tzLine}{HTML}{2B2A28}%
\definecolor{tzRule}{HTML}{B3B1AA}%
\definecolor{tzBad}{HTML}{C8322B}%
\definecolor{tzGood}{HTML}{1E8A3C}%
\begin{tikzpicture}[x=1cm, y=1cm, font=\sffamily\scriptsize,%
  nz/.style={-{Stealth[length=3.36pt]}, tzAmber, line width=1.20pt},%
  det/.style={tzLine, line width=0.98pt},%
  ref/.style={tzRule, dashed, line width=0.75pt},%
  dot/.style={circle, fill=white, draw=tzLine, line width=0.68pt, inner sep=0, minimum size=5.04pt}]%

\node[anchor=south west, font=\sffamily\footnotesize, text=tzInk, inner sep=0] at (0.05,4.898) {White noise};
\node[anchor=north west, align=left, font={\sffamily\scriptsize\hyphenpenalty=10000\relax}, text=tzInk, text width=2.90cm, inner sep=0] at (0.05,4.778) {a new offset at every action};
\begin{scope}[shift={(3.600,4.257)}]
\draw[tzInk!70, dashed, line width=0.68pt] (0,0) -- (2.209,1.076);
\draw[tzWNoise, line width=1.27pt, line join=round] (0.000,-0.000) -- (-0.091,-0.171) -- (0.401,-0.155) -- (0.735,-0.469) -- (0.725,-0.555) -- (0.595,-0.394) -- (0.935,-0.180) -- (1.689,0.227) -- (1.441,0.233) -- (1.685,-0.283) -- (1.647,0.429) -- (0.997,0.136) -- (1.117,0.469) -- (1.866,0.739) -- (1.584,0.306) -- (1.199,0.869) -- (1.375,0.242) -- (1.903,0.401) -- (2.337,0.262) -- (1.775,0.446) -- (1.635,0.694) -- (1.918,0.401) -- (1.994,0.240) -- (1.340,0.611) -- (1.501,0.956) -- (1.146,1.049) -- (1.047,0.557) -- (0.456,0.919) -- (0.498,0.917) -- (0.665,0.931) -- (0.341,1.051) -- (0.659,1.216) -- (0.898,1.555) -- (1.520,1.257) -- (1.656,1.416) -- (1.961,1.045) -- (2.325,0.987) -- (2.044,0.780) -- (2.424,0.946) -- (2.120,0.873) -- (2.700,0.801) -- (2.748,0.787) -- (2.950,0.849) -- (3.072,0.888) -- (3.163,0.547) -- (2.971,0.770) -- (2.703,0.828) -- (2.287,0.725) -- (2.209,1.076);
\foreach \p in {{(-0.091,-0.171)},{(0.401,-0.155)},{(0.735,-0.469)},{(0.725,-0.555)},{(0.595,-0.394)},{(0.935,-0.180)},{(1.689,0.227)},{(1.441,0.233)},{(1.685,-0.283)},{(1.647,0.429)},{(0.997,0.136)},{(1.117,0.469)},{(1.866,0.739)},{(1.584,0.306)},{(1.199,0.869)},{(1.375,0.242)},{(1.903,0.401)},{(2.337,0.262)},{(1.775,0.446)},{(1.635,0.694)},{(1.918,0.401)},{(1.994,0.240)},{(1.340,0.611)},{(1.501,0.956)},{(1.146,1.049)},{(1.047,0.557)},{(0.456,0.919)},{(0.498,0.917)},{(0.665,0.931)},{(0.341,1.051)},{(0.659,1.216)},{(0.898,1.555)},{(1.520,1.257)},{(1.656,1.416)},{(1.961,1.045)},{(2.325,0.987)},{(2.044,0.780)},{(2.424,0.946)},{(2.120,0.873)},{(2.700,0.801)},{(2.748,0.787)},{(2.950,0.849)},{(3.072,0.888)},{(3.163,0.547)},{(2.971,0.770)},{(2.703,0.828)},{(2.287,0.725)},{(2.209,1.076)}} \fill[tzWNoise] \p circle (0.031);
\filldraw[fill=white, draw=tzWNoise, line width=0.90pt] (1.375,0.242) circle (0.085);
\draw[tzInk, line width=0.60pt] (1.487,0.178) -- (2.175,-0.078);
\node[anchor=west, font=\sffamily\scriptsize, text=tzInk, inner sep=0.8pt] at (2.175,-0.078) {1};
\filldraw[fill=white, draw=tzWNoise, line width=0.90pt] (0.898,1.555) circle (0.085);
\node[anchor=south west, font=\sffamily\scriptsize, text=tzInk, inner sep=0] at (0.978,1.625) {2};
\filldraw[fill=white, draw=tzWNoise, line width=0.90pt] (2.209,1.076) circle (0.085);
\node[anchor=south west, font=\sffamily\scriptsize, text=tzInk, inner sep=0] at (2.289,1.146) {3};
\fill[tzInk] (0,0) circle (0.05);
\node[anchor=south, font=\sffamily\tiny, text=tzInk, inner sep=1pt] at (0,0.07) {start};
\end{scope}
\draw[tzRule, line width=0.75pt] (0,3.483) -- (8.50,3.483);
\node[anchor=south west, font=\sffamily\footnotesize, text=tzBlueT, inner sep=0] at (0.05,2.465) {Resampled offset};
\node[anchor=north west, align=left, font={\sffamily\scriptsize\hyphenpenalty=10000\relax}, text=tzInk, text width=2.90cm, inner sep=0] at (0.05,2.345) {a new offset at every decision};
\begin{scope}[shift={(3.600,1.547)}]
\draw[tzInk!70, dashed, line width=0.68pt] (0,0) -- (2.209,1.076);
\draw[tzBlue, line width=1.27pt, line join=round] (0.000,-0.000) -- (0.085,0.016) -- (0.173,0.031) -- (0.258,0.045) -- (0.343,0.060) -- (0.431,0.076) -- (0.516,0.091) -- (0.601,0.107) -- (0.688,0.122) -- (0.774,0.136) -- (0.859,0.151) -- (0.944,0.167) -- (1.032,0.182) -- (1.117,0.198) -- (1.202,0.211) -- (1.290,0.227) -- (1.375,0.242) -- (1.346,0.324) -- (1.315,0.407) -- (1.286,0.489) -- (1.255,0.570) -- (1.226,0.652) -- (1.197,0.735) -- (1.166,0.816) -- (1.136,0.898) -- (1.107,0.981) -- (1.076,1.063) -- (1.047,1.144) -- (1.016,1.226) -- (0.987,1.309) -- (0.958,1.391) -- (0.927,1.472) -- (0.898,1.555) -- (0.979,1.524) -- (1.061,1.495) -- (1.144,1.464) -- (1.226,1.435) -- (1.307,1.406) -- (1.391,1.375) -- (1.472,1.346) -- (1.553,1.315) -- (1.635,1.286) -- (1.718,1.257) -- (1.800,1.226) -- (1.881,1.197) -- (1.965,1.167) -- (2.046,1.136) -- (2.127,1.107) -- (2.209,1.076);
\foreach \p in {{(0.085,0.016)},{(0.173,0.031)},{(0.258,0.045)},{(0.343,0.060)},{(0.431,0.076)},{(0.516,0.091)},{(0.601,0.107)},{(0.688,0.122)},{(0.774,0.136)},{(0.859,0.151)},{(0.944,0.167)},{(1.032,0.182)},{(1.117,0.198)},{(1.202,0.211)},{(1.290,0.227)},{(1.375,0.242)},{(1.346,0.324)},{(1.315,0.407)},{(1.286,0.489)},{(1.255,0.570)},{(1.226,0.652)},{(1.197,0.735)},{(1.166,0.816)},{(1.136,0.898)},{(1.107,0.981)},{(1.076,1.063)},{(1.047,1.144)},{(1.016,1.226)},{(0.987,1.309)},{(0.958,1.391)},{(0.927,1.472)},{(0.898,1.555)},{(0.979,1.524)},{(1.061,1.495)},{(1.144,1.464)},{(1.226,1.435)},{(1.307,1.406)},{(1.391,1.375)},{(1.472,1.346)},{(1.553,1.315)},{(1.635,1.286)},{(1.718,1.257)},{(1.800,1.226)},{(1.881,1.197)},{(1.965,1.167)},{(2.046,1.136)},{(2.127,1.107)},{(2.209,1.076)}} \fill[tzBlue] \p circle (0.031);
\filldraw[fill=white, draw=tzBlue, line width=0.90pt] (1.375,0.242) circle (0.085);
\node[anchor=south west, font=\sffamily\scriptsize, text=tzInk, inner sep=0] at (1.455,0.312) {1};
\filldraw[fill=white, draw=tzBlue, line width=0.90pt] (0.898,1.555) circle (0.085);
\node[anchor=south west, font=\sffamily\scriptsize, text=tzInk, inner sep=0] at (0.978,1.625) {2};
\filldraw[fill=white, draw=tzBlue, line width=0.90pt] (2.209,1.076) circle (0.085);
\node[anchor=south west, font=\sffamily\scriptsize, text=tzInk, inner sep=0] at (2.289,1.146) {3};
\fill[tzInk] (0,0) circle (0.05);
\node[anchor=south, font=\sffamily\tiny, text=tzInk, inner sep=1pt] at (0,0.07) {start};
\end{scope}
\draw[tzRule, line width=0.75pt] (0,1.327) -- (8.50,1.327);
\node[anchor=south west, font=\sffamily\footnotesize, text=tzTealT, inner sep=0] at (0.05,0.724) {Persistent offset (ours)};
\node[anchor=north west, align=left, font={\sffamily\scriptsize\hyphenpenalty=10000\relax}, text=tzInk, text width=2.90cm, inner sep=0] at (0.05,0.604) {one offset for all 3 decisions};
\begin{scope}[shift={(3.600,0.220)}]
\draw[tzInk!70, dashed, line width=0.68pt] (0,0) -- (4.125,0.727);
\draw[tzTeal, line width=1.27pt, line join=round] (0.000,0.000) -- (0.086,0.015) -- (0.172,0.030) -- (0.258,0.045) -- (0.344,0.061) -- (0.430,0.076) -- (0.516,0.091) -- (0.602,0.106) -- (0.688,0.121) -- (0.773,0.136) -- (0.859,0.152) -- (0.945,0.167) -- (1.031,0.182) -- (1.117,0.197) -- (1.203,0.212) -- (1.289,0.227) -- (1.375,0.242) -- (1.461,0.258) -- (1.547,0.273) -- (1.633,0.288) -- (1.719,0.303) -- (1.805,0.318) -- (1.891,0.333) -- (1.977,0.348) -- (2.063,0.364) -- (2.148,0.379) -- (2.234,0.394) -- (2.320,0.409) -- (2.406,0.424) -- (2.492,0.439) -- (2.578,0.455) -- (2.664,0.470) -- (2.750,0.485) -- (2.836,0.500) -- (2.922,0.515) -- (3.008,0.530) -- (3.094,0.545) -- (3.180,0.561) -- (3.266,0.576) -- (3.352,0.591) -- (3.438,0.606) -- (3.523,0.621) -- (3.609,0.636) -- (3.695,0.652) -- (3.781,0.667) -- (3.867,0.682) -- (3.953,0.697) -- (4.039,0.712) -- (4.125,0.727);
\foreach \p in {{(0.086,0.015)},{(0.172,0.030)},{(0.258,0.045)},{(0.344,0.061)},{(0.430,0.076)},{(0.516,0.091)},{(0.602,0.106)},{(0.688,0.121)},{(0.773,0.136)},{(0.859,0.152)},{(0.945,0.167)},{(1.031,0.182)},{(1.117,0.197)},{(1.203,0.212)},{(1.289,0.227)},{(1.375,0.242)},{(1.461,0.258)},{(1.547,0.273)},{(1.633,0.288)},{(1.719,0.303)},{(1.805,0.318)},{(1.891,0.333)},{(1.977,0.348)},{(2.063,0.364)},{(2.148,0.379)},{(2.234,0.394)},{(2.320,0.409)},{(2.406,0.424)},{(2.492,0.439)},{(2.578,0.455)},{(2.664,0.470)},{(2.750,0.485)},{(2.836,0.500)},{(2.922,0.515)},{(3.008,0.530)},{(3.094,0.545)},{(3.180,0.561)},{(3.266,0.576)},{(3.352,0.591)},{(3.438,0.606)},{(3.523,0.621)},{(3.609,0.636)},{(3.695,0.652)},{(3.781,0.667)},{(3.867,0.682)},{(3.953,0.697)},{(4.039,0.712)},{(4.125,0.727)}} \fill[tzTeal] \p circle (0.031);
\filldraw[fill=white, draw=tzTeal, line width=0.90pt] (1.375,0.242) circle (0.085);
\node[anchor=south west, font=\sffamily\scriptsize, text=tzInk, inner sep=0] at (1.455,0.312) {1};
\filldraw[fill=white, draw=tzTeal, line width=0.90pt] (2.750,0.485) circle (0.085);
\node[anchor=south west, font=\sffamily\scriptsize, text=tzInk, inner sep=0] at (2.830,0.555) {2};
\filldraw[fill=white, draw=tzTeal, line width=0.90pt] (4.125,0.727) circle (0.085);
\node[anchor=south west, font=\sffamily\scriptsize, text=tzInk, inner sep=0] at (4.205,0.797) {3};
\fill[tzInk] (0,0) circle (0.05);
\node[anchor=south, font=\sffamily\tiny, text=tzInk, inner sep=1pt] at (0,0.07) {start};
\end{scope}
\path (0,0) rectangle (8.50,6.193);
\end{tikzpicture}%
}}%
  \sbox{\methodboxc}{\scalebox{\methodscale}{\definecolor{tzAmber}{HTML}{D29A45}%
\definecolor{tzTeal}{HTML}{45A06F}%
\definecolor{tzBlue}{HTML}{5A82C6}%
\definecolor{tzWNoise}{HTML}{8F8D87}%
\definecolor{tzGray}{HTML}{1F1E1C}%
\definecolor{tzInk}{HTML}{111111}%
\definecolor{tzTealT}{HTML}{2B7A51}%
\definecolor{tzBlueT}{HTML}{4067A8}%
\definecolor{tzAmberT}{HTML}{BE8432}%
\definecolor{tzLine}{HTML}{2B2A28}%
\definecolor{tzRule}{HTML}{B3B1AA}%
\definecolor{tzBad}{HTML}{C8322B}%
\definecolor{tzGood}{HTML}{1E8A3C}%
\begin{tikzpicture}[x=1cm, y=1cm, font=\sffamily\scriptsize,%
  nz/.style={-{Stealth[length=3.36pt]}, tzAmber, line width=1.20pt},%
  det/.style={tzLine, line width=0.98pt},%
  ref/.style={tzRule, dashed, line width=0.75pt},%
  dot/.style={circle, fill=white, draw=tzLine, line width=0.68pt, inner sep=0, minimum size=5.04pt}]%

\def\dx{0.725}\def\yb{0.95}\def\xend{0.35+10*\dx}
\fill[tzTeal!10] ({0.35+3*\dx},0.12) rectangle ({0.35+6*\dx},1.95);
\draw[det] (0.35,\yb) -- (\xend,\yb);
\foreach \i in {0,...,10} \node[dot, minimum size=4.08pt] at (0.35+\i*\dx,\yb) {};
\node[anchor=west, font=\sffamily\scriptsize, text=tzInk] at ({\xend+0.08},\yb) {anchor};
\def\px{0.35+3*\dx}
\foreach \s in {0.16, 0.30, 0.44}{
  \draw[nz, line width=1.05pt] (\px,\yb) -- ({\px+3*\dx},{\yb+\s});
  \draw[nz, line width=1.05pt, tzAmber!60] (\px,\yb) -- ({\px+3*\dx},{\yb-\s});
  \draw[tzLine!70, line width=0.75pt] ({\px+3*\dx},{\yb+\s}) .. controls ({\px+4.5*\dx},{\yb+1.25*\s}) .. ({\xend},{\yb+1.1*\s});
  \draw[tzLine!70, line width=0.75pt] ({\px+3*\dx},{\yb-\s}) .. controls ({\px+4.5*\dx},{\yb-1.25*\s}) .. ({\xend},{\yb-1.1*\s});
}
\fill[tzLine] (\px,\yb) circle (2.16pt);
\draw[decorate, decoration={brace, amplitude=3pt}, tzAmber] (\px,{\yb+0.53}) -- ({\px+3*\dx},{\yb+0.53}) node[midway, above=2pt, font=\sffamily\scriptsize, text=tzAmberT] {same offset, 3 decisions};
\node[font=\sffamily\scriptsize, text=tzInk, anchor=south] at ({0.35+1.5*\dx},{\yb+0.07}) {unperturbed};
\node[font=\sffamily\scriptsize, text=tzInk, anchor=north] at (\px,{\yb-0.08}) {$P$};
\node[font=\sffamily\scriptsize, text=tzInk, anchor=south] at ({0.35+9.7*\dx},1.58) {unperturbed again};
\node[font=\sffamily\scriptsize, text=tzInk, anchor=west] at ({\xend+0.08},{\yb+0.5}) {$+\boldsymbol{\epsilon}$};
\node[font=\sffamily\scriptsize, text=tzInk, anchor=west] at ({\xend+0.08},{\yb-0.5}) {$-\boldsymbol{\epsilon}$};
\node[font=\sffamily\scriptsize, text=tzInk, anchor=north] at (0.35,{\yb-0.08}) {0};
\node[font=\sffamily\scriptsize, text=tzInk, anchor=north east] at ({\xend},0.40) {decision};

\end{tikzpicture}%
}}%
  \begin{minipage}[b]{\dimexpr0.5\linewidth-0.4pt\relax}
    \raggedright
    \begin{subfigure}{\dimexpr\linewidth-\methodpad\relax}
      \centering
      \usebox{\methodboxa}
      \caption{Placement: output-space perturbation}
      \label{fig:method_depth}
    \end{subfigure}\par
    \vspace{\methodpad}%
    {\color[HTML]{C9C7C0}\hrule height 0.8pt}%
    \vspace{\methodpad}%
    \setcounter{subfigure}{2}%
    \begin{subfigure}{\dimexpr\linewidth-\methodpad\relax}
      \centering
      \usebox{\methodboxc}
      \caption{Timing: windowed exploration.}
      \label{fig:method_window}
    \end{subfigure}
  \end{minipage}%
  {\color[HTML]{C9C7C0}\vrule width 0.8pt}%
  \begin{minipage}[b]{\dimexpr0.5\linewidth-0.4pt\relax}
    \setcounter{subfigure}{1}%
    \hspace*{\methodpad}%
    \begin{subfigure}{\dimexpr\linewidth-\methodpad\relax}
      \centering
      \usebox{\methodboxb}
      \caption{Structure: temporally coherent perturbation.}
      \label{fig:method_shape}
    \end{subfigure}
  \end{minipage}
 \caption{\textbf{\ours structures exploration with three components.}
 \textbf{(a)} \emph{Placement: output-space perturbation.} The percentages give the median share of an injected perturbation that arrives at the executed action in its own direction, on Cosmos Policy.
  \textbf{(b)} \emph{Structure: temporally coherent perturbation}, hand seen from above. One offset is held over the chunk and over consecutive decisions, so the hand moves in one direction, and further than with white noise or an offset redrawn at every decision.
  \textbf{(c)} \emph{Timing: windowed exploration.} The nudge acts only inside a short window; rollouts branch in mirrored pairs.
  }
  \label{fig:method}
  \vspace{-1em}
\end{figure*}

\noindent\textbf{Structured exploration in diffusion-based generative policies.}
Prior work makes different choices about where exploration noise enters, how it is coordinated over time, and when it is applied.
Regarding where noise enters, DDPO~\cite{black2023ddpo} and Flow-GRPO~\cite{liu2025flowgrpo} apply policy-gradient RL to image generation by treating denoising as a multi-step decision-making problem. Flow-GRPO converts the deterministic flow matching ordinary differential equation (ODE) into a stochastic differential equation (SDE) to obtain the stochastic sampling that RL requires.
For robot control, DPPO~\cite{ren2024dppo} fine-tunes the last denoising steps of diffusion policies with PPO, using the sampler's own noise for exploration. ReinFlow~\cite{zhang2025reinflow} injects noise at every denoising step of flow policies and learns its scale.
In all these methods, exploration noise enters inside the denoising chain. More recently, StructRL~\cite{yang2026structrl} perturbs only the final action of flow-matching VLAs.
For temporal coordination, DDPG~\cite{lillicrap2015ddpg}, gSDE~\cite{raffin2021gsde} or colored-noise methods~\cite{eberhard2023pink,hollenstein2024colored} correlate exploration across successive actions. Q-chunking~\cite{li2025qchunking} samples whole chunks from a flow prior, inheriting within-chunk coherence from offline data rather than imposing it.
Exploration timing is a separate choice: earlier work studies when to explore~\cite{pislar2021when} or uses pretrained roll-in policies to reach useful starting states~\cite{uchendu2022jsrl}. In VLA post-training, Z-1~\cite{cao2026z1} organizes exploration with shared-prefix and tree-structured branching. In this work, we first investigate exploration design through inference-time scaling, then use the findings to develop three components of \ourmodel: output-space perturbation, temporally coherent perturbation, and windowed exploration.

\noindent\textbf{Multi-task RL.}
Prior methods improve a shared robot policy across multiple tasks.
RIPT-VLA~\cite{tan2025ript} combines leave-one-out advantage estimation with dynamic rollout sampling, while RLinf-VLA~\cite{zang2026rlinfvla} supports joint GRPO training on LIBERO tasks.
For flow-based VLAs, $\pi_{\text{RL}}$~\cite{chen2025pirl} enables policy-gradient updates through stochastic sampling and demonstrates multi-task training on MetaWorld.
LWD~\cite{wang2026lwd} improves a shared policy through critic-based learning from pooled real-world experience and human interventions.
On RoboCasa, Hu et al.~\cite{hu2026simplerecipe} study continual RL and include a joint-training baseline on only four simple tasks, whereas Z-1~\cite{cao2026z1} applies task category specific GRPO updates.
We introduce a common structured exploration scheme for both WAMs and VLAs, and perform joint RL training for all $24$ RoboCasa tasks using a single shared adapter, without task-specific specialists or subsequent distillation.

\section{Method}
\label{sec:method}

\begin{figure*}[t]
  \centering
  \begin{subfigure}[t]{0.325\linewidth}
    \centering
    \includegraphics[width=\linewidth]{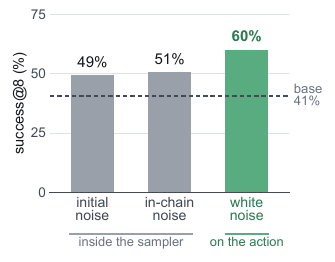}
    \caption{Where the noise enters.}
    \label{fig:inference_site}
  \end{subfigure}\hfill
  \begin{subfigure}[t]{0.325\linewidth}
    \centering
    \includegraphics[width=\linewidth]{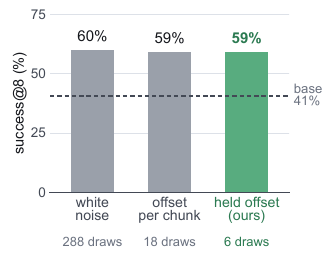}
    \caption{Shape of the noise on the action.}
    \label{fig:inference_shape}
  \end{subfigure}\hfill
  \begin{subfigure}[t]{0.325\linewidth}
    \centering
    \includegraphics[width=\linewidth]{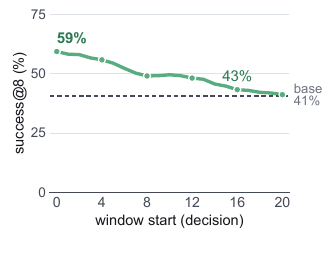}
    \caption{When the noise is applied.}
    \label{fig:inference_window}
  \end{subfigure}
  \caption{\textbf{Inference-time scaling of the base policy along the three axes}, without training.
  success@8 is the share of scenes solved by at least one of $8$ perturbed attempts; the noise acts during three decisions (dashed: single-attempt success of the base policy without noise).
  \textbf{(a)} White noise solves more scenes on the executed action than inside the sampler (eight tasks, $20$ held-out scenes each).
  \textbf{(b)} On the action and at the same displacement per decision, the three shapes solve the same share of scenes, but with $288$, $18$ and $6$ random values per window.
  \textbf{(c)} The held offset helps most in early windows and no longer helps in late ones.}
  \label{fig:inference}
  \vspace{-1em}
\end{figure*}

Exploration in diffusion- and flow-based robot policies spans denoising steps, action chunks, and the task episode.
This large exploration space requires careful design to produce useful behavioral variation with limited interaction.
We first formulate the learning problem, then study exploration in pretrained policies without updating their parameters.
The resulting findings motivate \ourmodel, which combines an optimized exploration strategy with GRPO.

\subsection{Problem Formulation}
\label{sec:formulation}

We consider RL fine-tuning of a pretrained robot policy across a set of manipulation tasks.
At each policy decision $t$, the policy observes $o_t$, including the task instruction, robot state and multi-view images, and generates a chunk of $H$ actions through $K$ denoising steps.
The first $H_e \leq H$ actions are executed before acquiring a new observation and generating the next chunk.
We distinguish a \emph{denoising step}, an internal iteration of action generation; an \emph{action step}, one executed control command; and a \emph{policy decision}, one observation-conditioned chunk prediction.

Let $\boldsymbol{\mu}_\theta(o_t;\mathbf{z}) \in \mathbb{R}^{H_e \times D}$ denote the executed portion of the chunk produced by the denoiser from initial noise $\mathbf{z}$.
We use a fixed $\mathbf{z}$ and deterministic denoising as the unperturbed reference, abbreviated as $\boldsymbol{\mu}_\theta(o_t)$.
Its $h$-th action is denoted by $\boldsymbol{\mu}_{\theta,h}(o_t)$.
Exploration modifies the generated actions during policy rollout in online RL.

Each episode yields a binary task success signal.
We use the return
\begin{equation}
  R =
  \begin{cases}
    \gamma^{T}, & \text{if the task succeeds after $T$ decisions},\\
    0, & \text{otherwise},
  \end{cases}
  \label{eq:return}
\end{equation}
where $\gamma$ is the discount factor. Our goal is to improve expected return across tasks using a unified policy.

\subsection{Inference-time Exploration Study}
\label{sec:preliminary}

We first examine how exploration design affects the ability of a frozen pretrained policy to discover successful trajectories.
The study uses Cosmos Policy~\cite{kim2026cosmospolicy} on 8 RoboCasa tasks~\cite{nasiriany2024robocasa} with the lowest base-policy success rates, ranging from $21\%$ to $56\%$.
These comprise four pick-and-place tasks, two coffee-machine setup and serving tasks, and two stove-control tasks.
We evaluate $20$ episodes in held-out scenes per task and make 8 perturbed attempts per scene.
Perturbations are applied only to the action chunk latents and not to any of the additional modalities predicted by the model. Moreover, they are constrained to a window of three consecutive policy decisions~\cite{li2026mixgrpo}.
We report \emph{success@8}: the fraction of episodes solved by at least one of the eight attempts.
This measures the potential to discover successful trajectories through repeated exploration.
The unperturbed policy achieves $41\%$ mean success rate.

\noindent\textbf{Perturbation placement: where does noise enter?}
\label{sec:onestep}
We compare three mechanisms of perturbing action generation in the denoising process, as illustrated in \Cref{fig:method_depth}:
(1) \emph{Initial noise perturbation} changes the input $\mathbf{z}$ before denoising begins.
(2) \emph{In-chain perturbation} injects noise at every denoising step.
(3) \emph{Output-space perturbation} adds noise directly to the final generated actions, without further denoising.
Thus, the first two approaches explore through the sampler, whereas the third directly modifies its output.
As shown in \Cref{fig:inference_site}, initial noise and in-chain perturbations achieve $49\%$ and $51\%$ success@8, respectively, while output-space perturbations reach $60\%$.

To examine how intermediate perturbations affect the final output, we additionally perform a sensitivity analysis on Cosmos Policy. For a fixed policy input, we compare an unperturbed generation with a generation in which a perturbation $\mathbf{e}$ is added to the action latents at one selected denoising step.
We then run the remaining steps deterministically and measure the difference $\Delta\mathbf{a}$ between the final executed action chunks. After flattening the corresponding action coordinates, we measure the sensitivity
$q =
  \frac{\langle \Delta\mathbf{a}, \mathbf{e}\rangle}
       {\|\mathbf{e}\|^2}.
$ 
This quantity measures the output change along the injected direction relative to the perturbation magnitude.

\begin{table}[t]
\caption{\textbf{Sensitivity to an injected perturbation, Cosmos Policy.}
Values report the median of $100q$ over $640$ perturbations: four for one decision of the base policy in each of $160$ held-out scenes ($8$ tasks $\times$ $20$ scenes).
Cosmos Policy uses five denoising steps.
}
\centering
\footnotesize
\setlength{\tabcolsep}{4pt}
\begin{tabular}{@{}l ccccc c@{}}
\toprule
 & \multicolumn{5}{c}{In-chain injection step} & Output \\
\cmidrule(lr){2-6}
Perturbation & 1 & 2 & 3 & 4 & 5 & space \\
\midrule
Constant offset & 0.09 & 0.10 & 0.22 & 0.35 & 0.76 & 100 \\
White noise     & 0.03 & 0.05 & 0.09 & 0.15 & 0.31 & 100 \\
\bottomrule
\end{tabular}
\label{tab:dilution_cosmos}
\vspace{-1em}
\end{table}

\Cref{tab:dilution_cosmos} shows the sensitivity results for each of the five denoising steps with independent white noise and a constant offset shared across action steps. The median sensitivity $q$ is below $1\%$ for all five in-chain injection locations.
In contrast, directly adding the perturbation to the final action gives $\Delta\mathbf{a}=\mathbf{e}$ in the additive action representation. This probe shows that the effect of an in-chain perturbation on the executed action in Cosmos  Policy is very limited.
Therefore, they provide limited exploration, which motivates perturbations directly in output space. The corresponding sensitivity analysis for $\pi_{0.5}$
shows weaker attenuation of in-chain perturbations than
in Cosmos Policy (Appendix~\ref{sec:supp_sensitivity_pi05}).

\noindent\textbf{Perturbation structure: how is noise shared?}
\label{sec:held}
We next fix the injection location to the action output and compare three noise structures illustrated in \Cref{fig:inference_shape}:
(1) \emph{White noise} samples an independent perturbation for every action step.
(2) An \emph{offset per chunk} shares a single perturbation vector across the executed actions of a chunk but resamples it at the next policy decision.
(3) A \emph{persistent offset} uses the same vector across all action steps and all subsequent decisions in the exploration window.

For a window of $L$ decisions, $H_e$ executed actions per decision, and $d$ perturbed dimensions per action, these structures require $LH_ed$, $Ld$, and $d$ independent scalar samples, respectively.
In our study ($L=3$, $H_e=16$, $d=6$), this gives $288$, $18$ and $6$ values per window (\cref{fig:inference_shape}).

We calibrate perturbation scales to match the end-effector displacement per decision across the compared approaches. White noise achieves $60\%$ success@8, while both per-chunk and persistent offsets achieve $59\%$, as shown in  \Cref{fig:inference_shape}.
Thus, temporal sharing substantially reduces the number of independent exploration variables while retaining similar observed success@8.

We compare a persistent offset with offsets resampled at each policy decision, at the same noise scale, by the median displacement of the end effector from the unperturbed rollout of the same scene.
After three decisions, the persistent offset reaches $3.3$\,cm and $17^\circ$ with a single draw of $6$ random values, against $2.3$\,cm and $10^\circ$ for three independent draws ($18$ values). A persistent offset accumulates, whereas independent offsets partly cancel.
The results suggest that persistent noise structures within and across action chunks achieve comparable exploration performance with far fewer random variables.

\noindent\textbf{Exploration timing: when should noise be applied?}
\label{sec:window}
Finally, we fix the perturbation to a persistent output-space offset and vary the start of the three-decision exploration window, as shown in \Cref{fig:method_window}.
Outside this window, the policy executes without additional perturbations.
\Cref{fig:inference_window} presents the success@8 results per starting decision. A window starting at the first decision achieves $59\%$ success@8, whereas a window starting at decision $16$ achieves $43\%$, close to the $41\%$ baseline.
These results motivate selecting exploration windows according to their measured effectiveness.

\subsection{The Proposed RL Algorithm: PACE-GRPO}
\label{sec:our_model}

Building on these findings, \ourmodel combines output-space perturbation, temporal offset sharing, and windowed exploration (\cref{fig:method}).
We use a GRPO-style update, motivated by the effectiveness of GRPO in language models~\cite{shao2024deepseekmath} and image generators~\cite{liu2025flowgrpo}.
The following describes exploration, rollout collection, policy optimization, and joint training across tasks.

\noindent\textbf{Structured action perturbations.}
For each exploring rollout, we sample one Gaussian vector $\boldsymbol{\epsilon}$ on a set of selected action dimensions $\mathcal{A}$, with $\epsilon_d \sim \mathcal{N}(0,1)$ for $d\in\mathcal{A}$ and zero elsewhere.
We define an exploration window of $L$ consecutive decisions starting at $P$:
\begin{equation}
  \mathcal{W}(P)=\{P,\ldots,P+L-1\}.
  \label{eq:window}
\end{equation}
The same vector is added to every executed action within this window:
\begin{align}
  \mathbf{a}_{t,h}
  &= \boldsymbol{\mu}_{\theta,h}(o_t)+\mathbf{c}_{t,h},
  \label{eq:nudge}\\
  \mathbf{c}_{t,h}
  &= \sigma\boldsymbol{\epsilon}\,
     \mathbb{I}[t\in\mathcal{W}(P)],
  \qquad h=1,\ldots,H_e.
  \label{eq:held}
\end{align}
Here, $\sigma$ controls the perturbation scale.
Denoising remains deterministic, and the policy continues to condition each new chunk on the latest observation.
The shared offset therefore maintains a consistent perturbation direction while preserving closed-loop replanning.

\noindent\textbf{Exploration windows.}
We draw the window start $P$ from a task-specific window prior.
Let $r_m(P)$ be the fraction of perturbed rollouts that succeed for task $m$ at window start $P$, evaluated on training scenes where the frozen base policy fails.
This \emph{rescue rate} is estimated before RL training and differs from success@8, which aggregates multiple attempts per scene.
Window starts whose rescue rate is below a fraction $\kappa$ of the task's best are never drawn. The others are drawn with probability proportional to their rate, $p_m(P) \propto r_m(P)$.
The prior remains fixed during training. For each scene, $P$ is drawn from $p_m$ restricted to the starts at which the window fits within the anchor rollout. More details are provided in Appendix~\ref{sec:supp_prior}.

\noindent\textbf{Grouped rollout collection.}
\label{sec:group}
For each training scene, we first execute the current policy without perturbations to obtain an \emph{anchor} rollout.
After choosing $P$, we restore the simulator to the anchor state at that decision and collect $G$ exploring rollouts using \cref{eq:nudge,eq:held}. The exploring rollouts form $G/2$ antithetic pairs~\cite{salimans2017es}, whose two members use noise $\boldsymbol{\epsilon}$ and $-\boldsymbol{\epsilon}$ respectively.
All rollouts share the same prefix, and their continuation policies differ through their sampled offsets.
We index the anchor by $k=0$ and exploring rollouts by $k \in \{1,\ldots,G\}$.

Using the returns from \cref{eq:return}, we compute a leave-one-out advantage~\cite{kool2019buy}:
\begin{equation}
  A_k=R_k-\frac{1}{G}
      \sum_{\substack{j=0\\j\neq k}}^{G}R_j,
  \qquad k \in \{1,\ldots,G\}.
  \label{eq:adv}
\end{equation}
The anchor's return enters the baseline, but the anchor itself is excluded from the first term of the objective in \cref{eq:objective}, since its action is the unperturbed prediction and not a sample.
We discard every group in which all rollouts succeed or all fail, and train on the mixed groups only.

\noindent\textbf{Action scoring and gradient computation.}
Since the same offset is added to every executed action in a chunk, we score the chunk mean over these actions, $\bar{\mathbf{a}}_{k,t}=H_e^{-1}\sum_h\mathbf{a}_{k,t,h}$.
At collection, window decisions satisfy
$\bar{\mathbf a}_{k,t}
  = \bar{\boldsymbol\mu}_{\theta_{\mathrm{old}}}(o_{k,t})
    + \sigma\boldsymbol\epsilon_k,$
where $\theta_{\mathrm{old}}$ denotes the collection policy
and the bar denotes averaging over the $H_e$ executed actions.
Thus, chunk averaging preserves the sampled offset and its
scale $\sigma$.

To avoid backpropagating through the full denoising chain, we cache
$\mathbf{u}_{k,t}$, the partially denoised chunk fed to the final
denoising step under $\theta_{\mathrm{old}}$, and recompute only that step.
Let $\widetilde{\boldsymbol\mu}_{\theta,k,t}
=\widetilde{\boldsymbol\mu}_{\theta}(o_{k,t};\mathbf u_{k,t})
\in\mathbb R^{H_e\times D}$ denote the executed portion of
the recomputed chunk, and
$\bar{\widetilde{\boldsymbol\mu}}_{\theta,k,t}$ its mean.
At each window decision we define the Gaussian score

\begin{equation}
  s_{\theta,k,t}
  =
  \frac{1}{|\mathcal A|}
  \sum_{d\in\mathcal A}
  \log\mathcal N\!\left(
    \bar a_{k,t,d};
    \bar{\widetilde{\mu}}_{\theta,k,t,d},
    \sigma^2
  \right).
  \label{eq:logp}
\end{equation}

This score measures agreement between the predicted and
executed chunk means on the perturbed dimensions.
Collected actions, observations, and cached inputs are held
fixed and gradients flow through the final network call only.

\noindent\textbf{Policy update.}
We define the surrogate likelihood ratio
\begin{equation}
  \rho_{k,t}
  = \exp\!\left(
      s_{\theta,k,t}
      -s_{\theta_{\mathrm{old}},k,t}
    \right),
  \label{eq:ratio}
\end{equation}
with both scores evaluated on the same collected action,
observation, and cached input.

Using the group-relative advantages from \cref{eq:adv},
we maximize a critic-free, GRPO-inspired
objective~\cite{shao2024deepseekmath} with
clipping~\cite{schulman2017ppo} and reference regularization:
\begin{align}
  \mathcal J(\theta)
  ={}&
  \widehat{\mathbb E}_{k\geq1,\,t\in\mathcal W}
  \Big[
    \min\!\big(
      \rho_{k,t}A_k,
      \operatorname{clip}(\rho_{k,t},1-\delta,1+\delta)A_k
    \big)
  \Big]
  \nonumber\\
  &-\frac{\beta}{H_eD}
  \widehat{\mathbb E}_{k\geq 0,\,t\in\mathcal W}
  \Big[
    \big\|
      \widetilde{\boldsymbol\mu}_{\theta,k,t}
      -\widetilde{\boldsymbol\mu}_{\mathrm{ref},k,t}
    \big\|_F^2
  \Big].
  \label{eq:objective}
\end{align}
Here, $\delta$ is the clipping range, and $\beta$
controls regularization.
Advantages and old-policy scores remain fixed during
optimization.
Both empirical expectations average over retained groups and window decisions only.

The reference is the frozen pretrained policy, evaluated
at the same cached final-step input as the current policy.
The penalty compares their final-step outputs across all
$H_e$ executed actions and all $D$ dimensions. The regularizer covers all executed actions and all action dimensions, and includes the anchor rollout.

\noindent\textbf{Multi-task training.}
\label{sec:multitask}
We freeze the pretrained weights and train a single low-rank
adapter~\cite{hu2022lora} shared across tasks.
Each collection iteration samples scenes from multiple tasks,
with window starts drawn from the corresponding task priors
$p_m(P)$.
We compute advantages within each scene.
Each optimizer step averages gradients over retained groups
pooled across tasks.
At deployment, we run the adapted policy without exploration
perturbations.

\section{Experiments}
\label{sec:experiments}

\providecommand{\tbd}{\todo{--}}

We evaluate \ours on three simulation benchmarks,
RoboCasa~\cite{nasiriany2024robocasa},
LIBERO-Plus~\cite{fei2025liberoplus}, and
DexSuite~\cite{houssaini2026dexsuite}, and on a real robot.
We use two generalist policies: Cosmos
Policy~\cite{kim2026cosmospolicy}, a world action model (WAM),
and $\pi_{0.5}$~\cite{pi2025pi05}, a vision-language-action
model (VLA).

\subsection{Experimental setup}
\label{sec:setup}

\noindent\textbf{Base policies.} Cosmos Policy is a $2$B world action model, and $\pi_{0.5}$
is a $3.6$B vision-language-action model.
On RoboCasa, both policies start from imitation-learning
checkpoints trained on all $24$ tasks.
The Cosmos Policy checkpoint was fine-tuned on $50$
demonstrations per task; for $\pi_{0.5}$, we use the public
RoboCasa checkpoint from~\cite{liu2026cig}.
In this benchmark, both policies receive three camera views
and the robot state, and predict action chunks with six
end-effector action components and one gripper command
per action.
On LIBERO-Plus, we use public checkpoints of both policies
trained by imitation on the original
LIBERO~\cite{liu2023libero} demonstrations.
On DexSuite, we fine-tune both policies on the $50$ expert
demonstrations per task released with the benchmark.
For the real-robot experiments, we fine-tune both policies
on $50$ real demonstrations per task.
All imitation fine-tuning precedes RL training.

\noindent\textbf{Implementation details.}
We freeze the base policy and train LoRA adapters. For $\pi_{0.5}$, the adapters are only applied to the action expert. Thus, we have $45.9$M trainable parameters for Cosmos Policy and $13.9$M for $\pi_{0.5}$.
Each training scene produces one anchor rollout and $G=16$ exploration rollouts organized into eight antithetic pairs~\cite{salimans2017es}.
Each RL update consists of four AdamW steps with a learning rate of $10^{-4}$.
The objective in \cref{eq:objective} uses a clipping range of $\delta=0.03$ and a penalty weight of $\beta=0.22$.
We perturb only the six end-effector action dimensions, with $\sigma=0.0375$ in normalized action units.
During RL, Cosmos Policy executes $H_e=16$ actions per decision and maintains each offset for $L=3$ decisions; $\pi_{0.5}$ uses $H_e=10$ and $L=5$.
The resulting exploration windows cover similar durations of $48$ and $50$ control steps for the two base policies respectively.
We use $\gamma=0.998$ for Cosmos Policy and $\gamma=0.998^{10/16}$ for $\pi_{0.5}$ to match discounting per control step.
We sample exploration windows from task-specific priors estimated using rescue rates on training scenes.

\begin{table}[t]
\centering
\caption{\textbf{Comparison with RGB-based state-of-the-art policies on RoboCasa.}
We report the average success rate across three seeds for all $24$ tasks.
}
\footnotesize
\setlength{\tabcolsep}{5pt}
\renewcommand{\arraystretch}{1.08}
\begin{tabular*}{\columnwidth}{@{\extracolsep{\fill}}l c@{}}
\toprule
\textbf{Method} & \textbf{Avg. SR (\%)} \\
\midrule
UWM~\cite{zhu2025uwm}                        & 60.8 \\
$\pi_{0}$~\cite{black2024pi0}                  & 62.5 \\
GR00T-N1.5~\cite{nvidia2025gr00tn1}                 & 64.1 \\
Video Policy~\cite{liang2025video}               & 66.0 \\
FLARE~\cite{zheng2025flare}                     & 66.4 \\
$\pi_{0.5}$~\cite{pi2025pi05}                & 65.8 \\
Cosmos Policy~\cite{kim2026cosmospolicy} (reported)   & 67.1 \\
\midrule
Cosmos Policy (reproduced) & 66.3$_{\pm 1.3}$ \\
Cosmos Policy + \ours      & 75.5$_{\pm 0.7}$ \\
$\pi_{0.5}$ (reproduced) & 66.1 $\pm 0.6$ \\
$\pi_{0.5}$ + \ours      & \textbf{78.6} $\pm 1.2$ \\
\bottomrule
\end{tabular*}
\label{tab:sota_robocasa24}
\end{table}

\subsection{Evaluation of PACE-GRPO on RoboCasa}
\label{sec:results_robocasa}

\begin{table}[t]
\centering
\caption{\textbf{Comparison with RL methods} on Cosmos Policy and $\pi_{0.5}$ in the eight-task RoboCasa setting, starting from the same base policy.
Mean success rate (\%); $\Delta$: gain over the base policy.}
\footnotesize
\setlength{\tabcolsep}{3.5pt}
\renewcommand{\arraystretch}{1.08}
\resizebox{\columnwidth}{!}{%
\begin{tabular}{@{}l l c c c c@{}}
\toprule
 & & \multicolumn{2}{c}{\textbf{Cosmos Policy}} & \multicolumn{2}{c}{$\boldsymbol{\pi_{0.5}}$} \\
\cmidrule(lr){3-4}\cmidrule(l){5-6}
\textbf{Method} & \textbf{Explores in} & \textbf{Success} & $\boldsymbol{\Delta}$ & \textbf{Success} & $\boldsymbol{\Delta}$ \\
\midrule
Base policy                        & --              & 39.3 & --      & 45.8 & -- \\
+ DSRL~\cite{wagenmaker2025dsrl}         & initial noise   & 38.6 & $-0.7$ & 47.8 & + 2.0 \\
+ $\pi_{RL}$~\cite{chen2025pirl} & denoising chain & -- & -- & 50.9 & $+5.1$ \\
+ Flow-GRPO~\cite{liu2025flowgrpo}       & denoising chain & 38.1 & $-1.2$  & 48.2 & $+2.4$ \\
+ \ours                                  & action output   & 54.3 & $+15.0$ & 55.9 & $+10.1$ \\
\bottomrule
\end{tabular}%
}
\label{tab:baselines}
\end{table}

\begin{table}[t]
\centering
\caption{\textbf{Ablations} on Cosmos Policy and $\pi_{0.5}$ in the 8-task RoboCasa setting. Each row changes one component of \ours\
and keeps the rest of the recipe. Average success rate (\%); $\Delta$: difference from \ours.
$^\dagger$First $20$ decisions for Cosmos Policy, first $32$ for $\pi_{0.5}$.}
\footnotesize
\setlength{\tabcolsep}{3.5pt}
\renewcommand{\arraystretch}{1.08}
\resizebox{\columnwidth}{!}{%
\begin{tabular}{@{}l c c c c@{}}
\toprule
 & \multicolumn{2}{c}{\textbf{Cosmos Policy}} & \multicolumn{2}{c}{$\boldsymbol{\pi_{0.5}}$} \\
\cmidrule(lr){2-3}\cmidrule(l){4-5}
\textbf{Variant} & \textbf{Avg. SR ($\%$)} & $\boldsymbol{\Delta}$ & \textbf{Avg. SR ($\%$}) & $\boldsymbol{\Delta}$ \\
\midrule
\ours & 54.3 & -- & 55.9 & -- \\
\midrule
Output-space $\to$ in-chain perturbations          & 20.1 & $-34.2$ & 47.1 & $-8.8$ \\
Persistent offset $\to$ white noise                & 43.7 & $-10.6$ & 49.4 & $-6.5$ \\
Persistent offset $\to$ offset per chunk           & 48.8 & $-5.5$  & 51.3 & $-4.6$ \\
Window $\to$ first $20$ / $32$ decisions$^\dagger$ & 50.4 & $-3.9$ & 52.0 & $-3.9$ \\
\bottomrule
\end{tabular}%
}
\label{tab:ablation}
\end{table}

We compare with prior methods on all $24$ RoboCasa tasks.
To limit computational cost, we conduct RL baseline
comparisons and ablations on the eight hard tasks described
in \Cref{sec:preliminary}.

\noindent\textbf{RL optimization details.}
Each RL update collects $544$ rollouts from $32$ new scenes
before group filtering.
Both policies are trained for $40$ updates in the eight-task
setting and $96$ updates in the $24$-task setting.
We select evaluation checkpoints using held-out validation
success.
Tasks with more base-policy failures receive more training
scenes.

\noindent\textbf{Evaluation protocol.}
Following Cosmos Policy, we evaluate on $50$ scenes per task
for each of three evaluation seeds, for a total of $150$ episodes
per task.
Evaluation uses kitchens-layout and object instances not seen
during RL training.
Cosmos Policy executes $16$ actions per chunk at
evaluation and $\pi_{0.5}$
executes $5$.

\noindent\textbf{Comparison with state-of-the-art methods.}
\Cref{tab:sota_robocasa24} reports mean success across all
$24$ RoboCasa tasks.
Relative to our reproduced baselines, \ourmodel improves
Cosmos Policy from $66.3\%$ to $75.5\%$ and $\pi_{0.5}$
from $66.1\%$ to $78.6\%$, gains of $9.2$ and $12.5$
percentage points, respectively.
The adapted $\pi_{0.5}$ achieves the highest average success rate. These results show that even strong imitation-trained
policies benefit substantially from RL post-training,
without additional expert demonstrations.
The gains are achieved with a single LoRA adapter per
policy, trained jointly across all $24$ tasks. We show per task results for the joint training setting in Appendix~\ref{sec:supp_per_task_results}. For both policies, the improvement is consistent across most of the tasks.

\noindent\textbf{Comparison with prior RL methods.}
\label{sec:baselines}
\label{sec:baselines}
We compare \ours with three prior methods that cover distinct ways of applying
RL to diffusion and flow policies (\cref{tab:baselines}):
DSRL~\cite{wagenmaker2025dsrl}, which steers a frozen policy through its
starting noise with an off-policy actor-critic;
Flow-GRPO~\cite{liu2025flowgrpo}, a critic-free method that applies GRPO with
sparse task rewards to noise injected in the sampling chain; and
$\pi_{\mathrm{RL}}$~\cite{chen2025pirl}, which fine-tunes the policy with PPO,
an on-policy actor-critic method.
DSRL and Flow-GRPO are evaluated on both base policies in the joint eight-task
setting, and $\pi_{\mathrm{RL}}$ additionally on $\pi_{0.5}$.
All methods are trained for the same number of RL updates.
With Cosmos Policy, neither DSRL nor Flow-GRPO improves over the base policy,
whereas \ours gains $15.0$ percentage points.

With $\pi_{0.5}$, DSRL and Flow-GRPO improve marginally over the base policy,
whereas with Cosmos Policy neither brings any improvement. This contrast matches
the attenuation pattern in our analysis: Cosmos Policy strongly attenuates
in-chain perturbations (\Cref{sec:onestep}), whereas in $\pi_{0.5}$ the starting
noise and the in-chain noise transfer more strongly to the final action
(Appendix~\ref{sec:supp_sensitivity_pi05}). The strongest baseline, $\pi_{\mathrm{RL}}$,
gains $5.1$ percentage points, compared with $10.1$ for \ours. Across both base
policies, \ours explores directly in action space and achieves larger success
gains than all evaluated baselines, which explore through the policy's sampler.

\begin{table}[t]
\centering
\caption{\textbf{Effect of RL task coverage on Cosmos Policy.}
Average success rate (\%) on the eight hard tasks, the remaining $16$ tasks, and all $24$ RoboCasa tasks.
Each RL configuration trains a single adapter jointly on the indicated tasks, except the last row, which trains $24$ separate adapters, one per task.
The remaining $16$ tasks are excluded from RL in the eight-task setting and included in the $24$-task setting.
Bold: best result with a single shared adapter.}
\footnotesize
\setlength{\tabcolsep}{3pt}
\renewcommand{\arraystretch}{1.08}
\begin{tabular*}{\columnwidth}{@{\extracolsep{\fill}}l c ccc@{}}
\toprule
\textbf{Method} & \textbf{RL tasks} & \textbf{Hard 8} & \textbf{Other 16} & \textbf{All 24} \\
\midrule
Base policy & -- & 39.3 & 79.9 & 66.3 \\
\quad + \ourmodel & 8 & \textbf{54.3} & 80.9 & 72.0 \\
\quad + \ourmodel & 24 & 51.9 & \textbf{87.3} & \textbf{75.5} \\
\midrule
\quad + \ourmodel & $24 \times 1$ & 60.4 & 92.1 & 81.5 \\
\bottomrule
\end{tabular*}
\label{tab:rl_task_coverage}
\end{table}

\noindent\textbf{Component ablations.}
\label{sec:ablations}
\Cref{tab:ablation} compares exploration variants of
\ourmodel in the joint eight-task RoboCasa setting.
In all cases, the model is trained for the same number of RL updates.
All four variants reduce mean success, with the same
ranking for both policies.
For \emph{perturbation placement}, replacing output-space
offsets with noise at every denoising step produces the
largest drop: $34.2$ percentage points for Cosmos Policy
and $8.8$ for $\pi_{0.5}$.
For \emph{perturbation structure}, we replace the persistent
offset shared across \ourmodel's exploration window with
either independent noise at each action step (``white noise'')
or an offset shared within each chunk but resampled at every
decision (``offset per chunk''). Both replacements reduce success for both policies, with
a smaller drop for the latter, corresponding to a more structured perturbation.
For \emph{exploration timing}, we perturb the first $20$
decisions for Cosmos Policy and the first $32$ for
$\pi_{0.5}$, instead of restricting perturbations to a short window.
This reduces success by $3.9$ percentage points for both
policies and substantially increases training time for
the same number of RL updates.
These results support combining output-space perturbations,
temporal sharing, and short selected exploration windows
for both base policies.

\noindent\textbf{RL task coverage.}
\Cref{tab:rl_task_coverage} compares shared adapters trained
on eight or all $24$ RoboCasa tasks, and separate adapters
trained per task, using Cosmos Policy.
Training on the eight hard tasks improves their mean
success by $15.0$ percentage points, while mean success
on the $16$ tasks excluded from RL remains close to the
base policy, increasing from approximately $80\%$ to $81\%$.
Thus, focused adaptation preserves average performance
on the remaining tasks.

The adapter trained on all $24$ tasks achieves higher
full-suite success than the eight-task adapter
($75.5\%$ versus $72.0\%$), but lower success on the
eight hard tasks.
Training a separate adapter per task reaches the highest
full-suite success, $81.5\%$, but requires $24$ task-specific
adapters and approximately six times the training compute
of the shared $24$-task adapter
(Appendix~\ref{sec:supp_single}).

\begin{figure*}[t]
    \centering
    \begin{subfigure}[b]{0.32\textwidth}
      \centering
      \includegraphics[width=\linewidth]{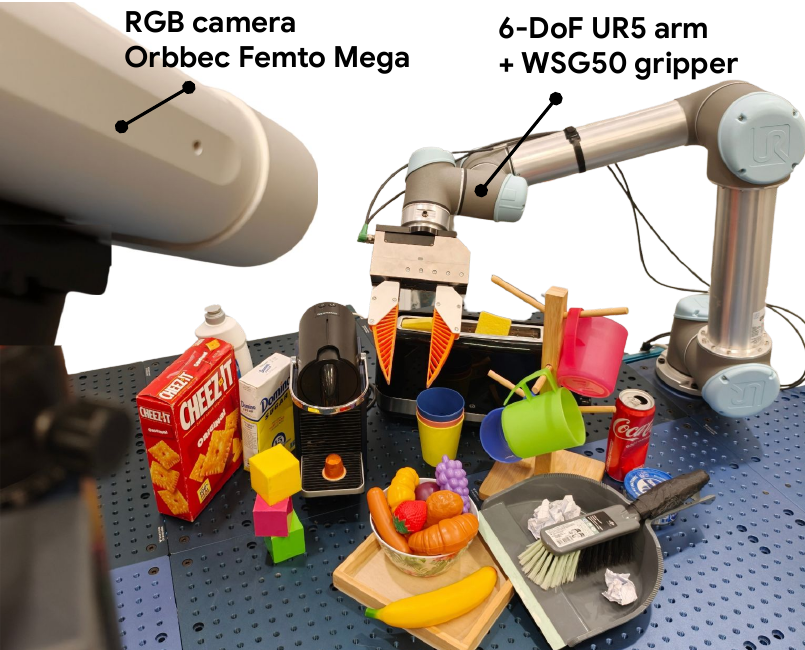}
      \caption{Robot setup}
      \label{fig:real:setup}
    \end{subfigure}\hfill
    \begin{subfigure}[b]{0.65\textwidth}
      \centering
      \includegraphics[width=\linewidth]{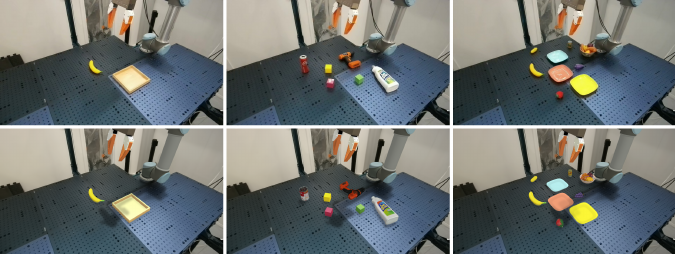}
      \caption{Real-to-sim reconstruction}
      \label{fig:real:twin}
    \end{subfigure}
    \caption{\textbf{Real-to-sim setup.}
    \subref{fig:real:setup} The UR5 setup.
    \subref{fig:real:twin} Matched initial observations from the real world (top) and the simulation twin (bottom).
    Columns show banana placement, cube stacking and fruit arrangement, from left to right.
    RL is performed in the twin.}
    \label{fig:real}
  \end{figure*}

\subsection{LIBERO-Plus}
\label{sec:libero}

\begin{table}[t]
  \centering
  \caption{\textbf{LIBERO-Plus results by perturbation dimension.}
  Success rates (\%) before (Base) and after RL with \ours.
  Each row reports success on episodes with the indicated
  perturbation; ``All'' pools all $10{,}030$ evaluation episodes.
  $\Delta$: change with respect to Base.}
  \label{tab:libero_axis}
  \footnotesize
  \setlength{\tabcolsep}{3pt}
  \resizebox{\linewidth}{!}{%
  \begin{tabular}{@{}lcccccc@{}}
    \toprule
    & \multicolumn{3}{c}{\textbf{Cosmos Policy}}
    & \multicolumn{3}{c}{$\boldsymbol{\pi_{0.5}}$} \\
    \cmidrule(lr){2-4} \cmidrule(l){5-7}
    \textbf{Perturbation}
    & Base & + \ours & $\Delta$
    & Base & + \ours & $\Delta$ \\
    \midrule
    Camera
    & 73.3 & 86.6 & $+13.3$ & 73.2 & 80.9 & $+7.7$ \\
    Robot
    & 55.4 & 75.0 & $+19.6$ & 76.6 & 82.0 & $+5.4$ \\
    Language
    & 89.5 & 92.3 & $+2.8$ & 87.1 & 89.1 & $+2.0$ \\
    Light
    & 98.4 & 99.8 & $+1.4$ & 97.2 & 97.3 & $+0.1$ \\
    Background
    & 86.8 & 92.4 & $+5.6$ & 96.1 & 97.9 & $+1.8$ \\
    Noise
    & 87.6 & 94.4 & $+6.8$ & 86.7 & 90.9 & $+4.2$ \\
    Layout
    & 85.0 & 86.9 & $+1.9$ & 86.5 & 87.6 & $+1.1$ \\
    \midrule
    \textbf{All}
    & 81.4 & \textbf{89.1} & $+7.7$
    & 85.2 & \textbf{88.6} & $+3.4$ \\
    \bottomrule
  \end{tabular}%
  }
\end{table}

\noindent\textbf{Setup.}
LIBERO-Plus~\cite{fei2025liberoplus} evaluates policies
trained on LIBERO~\cite{liu2023libero} under seven
perturbation dimensions: camera viewpoint, robot initial
state, language instruction, lighting, background texture,
sensor noise, and object layout.
It comprises $10{,}030$ episodes across $40$ tasks from
the Spatial, Object, Goal, and Long suites ($10$ tasks
each), with one perturbation dimension per evaluation episode.

Starting from the public LIBERO checkpoints, we train
one adapter per policy jointly on all $40$ tasks.
Training scenes are generated online by combining the
benchmark's perturbation mechanisms, using parameters,
assets, and instruction paraphrases disjoint from those
used in evaluation.
We train for $96$ RL updates, each collecting $1{,}088$
rollouts from $64$ new scenes, and select the checkpoint
with the highest success on a validation set disjoint
from both training and benchmark episodes.
Further training details are provided in
\cref{sec:supp_libero}.
Each benchmark episode is evaluated once, and overall
success pools all $10{,}030$ episodes.

\noindent\textbf{Results.}
\Cref{tab:libero_axis} shows that \ours raises overall
success from $81.4\%$ to $89.1\%$ for Cosmos Policy and from $85.2\%$ to $88.6\%$
for $\pi_{0.5}$.
Both policies achieve higher success across all seven
perturbation dimensions, with the largest gains on robot
initial state and camera viewpoint which hold the lowest zero-shot performance. For the rest of the axes with stronger zero-shot performance, PACE-GRPO post-training increases success rate as well. 
Both also improve across all four task suites
(\cref{tab:libero_suite}), with the largest gains on Goal
and Long for Cosmos Policy and on Long for $\pi_{0.5}$.

\subsection{DexSuite}
\label{sec:dexsuite}

\begin{table}[t]
  \centering
  \caption{\textbf{DexSuite results on the nine Allegro tasks.}
  Average success rates (\%) before (Base) and after RL with
  \ours, evaluated over $150$ episodes per task.
  $\Delta$: improvement in percentage points.}
  \label{tab:dexsuite}
  \footnotesize
  \setlength{\tabcolsep}{6pt}
  \begin{tabular}{@{}lccc@{}}
    \toprule
    \textbf{Policy} & Base & + \ours & $\Delta$ \\
    \midrule
    Cosmos Policy & 66.5 & \textbf{82.9} & $+16.4$ \\
    $\pi_{0.5}$   & 58.2 & \textbf{71.6} & $+13.4$ \\
    \bottomrule
  \end{tabular}
\end{table}

\noindent\textbf{Setup.}
We evaluate \ours on the nine Allegro-hand tasks of
DexSuite~\cite{houssaini2026dexsuite}, a dexterous manipulation simulation benchmark.
Starting from policies fine-tuned on the benchmark's
$50$ expert demonstrations per task, we train one adapter across all nine tasks.
Both policies use $80$ RL iterations, each collecting
rollouts from $36$ scenes with $16$ exploration rollouts
per scene.
Exploration perturbs both arm and hand action dimensions.
We evaluate the final checkpoint using $50$ scenes per
task for each of three evaluation seeds, for a total of $150$
episodes per task.

\noindent\textbf{Results.}
\Cref{tab:dexsuite} shows that \ours increases mean success
from $66.5\%$ to $82.9\%$ for Cosmos Policy and from
$58.2\%$ to $71.6\%$ for $\pi_{0.5}$.
Dexterous manipulation requires coordinated arm-and-hand
control and introduces additional hand degrees of freedom
into the exploration space.
The gains on both policies show that our structured
exploration remains effective in this setting, extending
beyond parallel-gripper manipulation.
Training details and per-task results are provided in
Appendix~\ref{sec:supp_dexsuite}.

\subsection{Real robot}
\label{sec:real}

\noindent\textbf{Setup.}
We evaluate whether RL post-training in simulation improves
performance on a real robot.
We use a UR5 arm with a Weiss WSG50 parallel gripper and
Fin Ray fingers (\cref{fig:real:setup}).
A fixed Orbbec Femto Mega RGB camera observes the workspace.
Policies receive its image together with the six joint
angles and gripper width, and output absolute joint and
gripper targets at $15$\,Hz.
The three tasks are placing a banana in a wooden box,
stacking three cubes, and placing three fruits on
designated plates.

\noindent\textbf{Real-to-sim-to-real training.}
We first fine-tune Cosmos Policy and $\pi_{0.5}$ by behavior
cloning on $50$ real demonstrations per task.
We then perform RL entirely in MuJoCo digital twins of
the three tasks, with randomized object poses and distractors.
The twins use calibrated robot and camera models, measured
object properties, and the same control interface as the
real robot.
Robot and object renders are composited over a background
from real recordings.
\Cref{fig:real:twin} compares real and simulated initial
observations for the three tasks.

One LoRA adapter per policy is trained jointly on six
grasp-and-place stages: one banana placement, two cube
placements, and three fruit placements.
Each RL episode covers a single stage, with earlier
placements already completed at initialization and a
reward based on stage success.
Each run uses $40$ RL updates, collecting $816$ rollouts
from $48$ scenes per update.
Cosmos Policy executes $H_e=32$ actions per decision and
holds each exploration offset for $L=3$ decisions;
$\pi_{0.5}$ uses $H_e=50$ and $L=2$.
Offsets perturb only the six arm joints.
After RL, we deploy the adapted policies on the real robot
without exploration perturbations.

\begin{table}[t]
  \centering
  \caption{\textbf{Real-robot evaluation.}
  Full-task success rates (\%), with task-completion
  scores (\%) in parentheses, over $10$ trials per task
  for each SFT and RL-adapted policy.
  RL is performed entirely in simulation.
  The final row averages the three tasks.}
  \label{tab:real}
  \footnotesize
  \setlength{\tabcolsep}{1.5pt}
  \renewcommand{\arraystretch}{1.08}
  \resizebox{\columnwidth}{!}{%
  \begin{tabular}{@{}lcccc@{}}
    \toprule
    & \multicolumn{2}{c}{\textbf{Cosmos Policy}}
    & \multicolumn{2}{c}{$\boldsymbol{\pi_{0.5}}$} \\
    \cmidrule(lr){2-3} \cmidrule(lr){4-5}
    \textbf{Task}
    & SFT & + \ours & SFT & + \ours \\
    \midrule
    Banana in box
    & 50.0 (55.0) & 90.0 (95.0)
    & 40.0 (50.0) & 80.0 (85.0) \\
    Stack three cubes
    & 10.0 (40.0) & 30.0 (72.5)
    & 10.0 (17.5) & 10.0 (40.0) \\
    Fruits on plates
    & 20.0 (43.3) & 60.0 (73.3)
    & 0.0 (15.0) & 20.0 (27.5) \\
    \midrule
    \textbf{Mean}
    & 26.7 (46.1) & \textbf{60.0 (80.3)}
    & 16.7 (27.5) & \textbf{36.7 (50.8)} \\
    \bottomrule
  \end{tabular}%
  }
\end{table}

\noindent\textbf{Evaluation protocol.}
We evaluate complete tasks in $10$ real trials per task
for each SFT and RL-adapted policy, with varied object
poses and distractors.
For Cosmos Policy, we evaluate update $24$, selected by
mean task-completion score on held-out simulation scenes.
For $\pi_{0.5}$, we evaluate the final update, $40$.
Full-task success requires all placements in the prescribed
order.
For a task with $N$ subtasks, including grasps, an episode
that completes $n$ subtasks receives a completion score
of $n/N$.
We report the completion score over the $10$ trials,
expressed as a percentage.

\noindent\textbf{Results.}
\Cref{tab:real} shows that RL performed entirely in simulation
raises mean real-world full-task success from $26.7\%$
to $60.0\%$ for Cosmos Policy and from $16.7\%$ to $36.7\%$
for $\pi_{0.5}$.
Mean task-completion scores increase on all three tasks
for both policies.
For $\pi_{0.5}$, cube-stacking completion improves even
though full-task success remains unchanged.
\Cref{fig:teaser} illustrates grasp correction on the real robot. Additional details and qualitative examples are provided in Appendix~\ref{sec:supp_real}.

\section{Conclusion}
\label{sec:conclusion}

We presented \ours, an online RL framework for post-training
generalist WAMs and VLAs through structured exploration.
Our inference-time study shows how perturbation placement,
temporal structure, and timing affect exploration effectiveness.
Guided by these findings, \ours combines output-space
perturbations, temporally coherent offsets, and short
exploration windows within a critic-free, GRPO-inspired training framework using sparse rewards.
Experiments on RoboCasa, LIBERO-Plus, DexSuite, and a real
robot demonstrate improvements for both policy architectures.
Comparisons with prior RL methods and component ablations
on both a WAM and a VLA support the proposed exploration
design.
Jointly training one adapter per policy on all $24$ RoboCasa
tasks raises mean success by over $9$ percentage points
for Cosmos Policy and over $12$ for $\pi_{0.5}$.
Improvements learned through RL in digital twins also
transfer to a physical UR5 arm.

\noindent\textbf{Limitations.}
Although \ours improves average performance across multiple tasks, training with more tasks yields smaller gains than focused adaptation: on the $24$ RoboCasa tasks, the shared Cosmos Policy adapter reaches $75.5\%$, against $81.5\%$ for one adapter per task.
Adaptive task sampling and exploration budgets may help balance task coverage and improvement.

\section*{LLM Usage Statement}
LLM-based tools (ChatGPT, Claude Code) were used to edit and refine author-written text, and to assist with experiment analysis and data preparation.
They also generated parts of the code and figures, which the authors reviewed and edited. They were not used for research ideas, hypotheses, claims or conclusions. The authors take full responsibility for all content.

\iftoggle{cvprfinal}{%
\section*{Acknowledgments}
This work was granted access to the HPC resources of IDRIS under the allocation
AD011014688R2, AD010618141 and A0211018312 made by GENCI. 
It was funded in part by the French government under management of Agence Nationale de la Recherche as part of the “France 2030" program, reference ANR-23-IACL-0008 (PR[AI]RIE-PSAI projet), the ANR project 3D-GEM (ANR-25-CE23-7777-01), and the Paris Île-de-France Région in the frame of the DIM AI4IDF. 
We acknowledge the EuroHPC Joint Undertaking for awarding this project access to the EuroHPC supercomputer LUMI, hosted by CSC (Finland) and the LUMI consortium through a EuroHPC Benchmark Access call. Cordelia
Schmid would like to acknowledge the support by the K\"{o}rber European Science
Prize.
}{}

{
    \small
    \bibliographystyle{ieeenat_fullname}
    \bibliography{main}
}

\clearpage
\renewcommand{\thetitle}{Rethinking Exploration in Online RL with Diffusion-Based Robot Policies}
\maketitlesupplementary

\appendix
\crefname{appendix}{Sec.}{Secs.}\Crefname{appendix}{Section}{Sections}
\crefname{subappendix}{Sec.}{Secs.}\Crefname{subappendix}{Section}{Sections}
\setcounter{table}{0}\renewcommand{\thetable}{S\arabic{table}}\renewcommand{\theHtable}{S\arabic{table}}
\setcounter{figure}{0}\renewcommand{\thefigure}{S\arabic{figure}}\renewcommand{\theHfigure}{S\arabic{figure}}
\setcounter{equation}{0}\renewcommand{\theequation}{S\arabic{equation}}\renewcommand{\theHequation}{S\arabic{equation}}
\renewcommand{\thealgorithm}{S\arabic{algorithm}}\def\theHalgorithm{S\arabic{algorithm}}

\noindent This supplement provides the algorithm and
implementation details (\cref{sec:supp_impl}),
additional RoboCasa results (\cref{sec:supp_robocasa}).
It also provides training details and additional results
for LIBERO-Plus (\cref{sec:supp_libero}),
DexSuite (\cref{sec:supp_dexsuite}),
and the real-robot experiments (\cref{sec:supp_real}).

\section{Algorithm and implementation details}
\label{sec:supp_impl}

\Cref{alg:pace} describes one RL update of \ours,
including rollout collection and policy optimization.
Notation and equation references follow
\cref{sec:our_model}.
\Cref{tab:supp_hparams} lists the settings for the joint
$24$-task RoboCasa runs with Cosmos Policy and $\pi_{0.5}$.

\begin{algorithm}[t]
\caption{One RL update of \ours.}
\label{alg:pace}
\small
\providecommand{\algformula}[1]{%
  \Statex \hfill #1 \hfill\mbox{}%
}
\begin{algorithmic}[1]
\Require Policy $\boldsymbol{\mu}_\theta$ with trainable
LoRA parameters $\theta$, frozen reference
$\boldsymbol{\mu}_{\mathrm{ref}}$, window priors $p_m$,
perturbed dimensions $\mathcal A$, offset scale $\sigma$, window length $L$, group size $G$, scenes per update $N$, clipping range $\delta$, regularization weight $\beta$

\Statex \textbf{Rollout collection}
\State $\theta_{\mathrm{old}}\gets\theta$,
       $\mathcal B\gets\emptyset$
\Statex Cache observations, executed chunk means, final-step
inputs, and old-policy scores during collection.
\For{$n=1,\ldots,N$} \Comment{new scene, task $m$}
  \State Roll out $\boldsymbol{\mu}_{\theta_{\mathrm{old}}}$ unperturbed; get return $R_0$ \Comment{anchor}
  \State Draw $P \sim p_m$; \; $\mathcal{W} \gets \{P, \ldots, P{+}L{-}1\}$ \Comment{window}
  \State $k \leftarrow 0$
  \For{$i=1,\ldots,G/2$}
    \State $\epsilon_{i,d}\sim\mathcal N(0,1)$
           for $d\in\mathcal A$, 0 otherwise
    \For{$\boldsymbol\epsilon\in
          \{\boldsymbol\epsilon_i,-\boldsymbol\epsilon_i\}$}
          \Comment{antithetic pair}
      \State $k\gets k+1$
      \State Restore the anchor state at decision $P$
      \State Roll out, offset in the window only: \Comment{\cref{eq:held}}
      \algformula{$\mathbf{a}_{t,h} = \boldsymbol{\mu}_{\theta_{\mathrm{old}},h}(o_t) + \sigma\boldsymbol{\epsilon}\,\mathbb{I}[t \in \mathcal{W}]$; \ get return $R_k$}
    \EndFor
  \EndFor
  \If{the group contains both successes and failures}
    \State Compute exploring-rollout advantages:
           \Comment{\cref{eq:adv}}
    \For{$k=1, \ldots, G$}
    \algformula{%
      $A_k\gets R_k-\frac{1}{G}
      \sum_{\substack{j=0\\j\neq k}}^{G}R_j,
      \quad k=1,\ldots,G$
    }
    \State Add window records to
           $\mathcal B$, retaining scene indices and advantages
    \EndFor
  \EndIf
\EndFor

\Statex \rule{0pt}{2ex}\textbf{Policy optimization}
\State If $\mathcal B=\emptyset$, return $\theta$
\State Randomly split $\mathcal B$ into four minibatches
\For{each minibatch}
  \State Recompute
         $\widetilde{\boldsymbol\mu}_{\theta,k,t}$ and
         $\widetilde{\boldsymbol\mu}_{\mathrm{ref},k,t}$
         using the same cached $(o_{k,t},\mathbf u_{k,t})$
  \State Log-likelihood of the mean executed action: \Comment{\cref{eq:logp}}
  \algformula{$s_{\theta,k,t} \gets \frac{1}{|\mathcal{A}|}\sum_{d \in \mathcal{A}} \log\mathcal{N}\big(\bar a_{k,t,d};\ \bar\mu_{\theta,k,t,d},\ \sigma^2\big)$} 
  \State Likelihood ratio, new over old policy: \Comment{\cref{eq:ratio}}
  \algformula{$\rho_{k,t} \gets \exp(s_{\theta,k,t} - s_{\theta_{\mathrm{old}},k,t})$}
  \State Objective, policy term minus reference term: \Comment{\cref{eq:objective}}
  \algformula{$\mathcal{J} \gets \operatorname{mean}\limits_{k \geq 1,\,t}\,\min\!\big(\rho_{k,t}A_k,\ \operatorname{clip}(\rho_{k,t}, 1{-}\delta, 1{+}\delta)\,A_k\big)$}
  \algformula{$-\ \frac{\beta}{H_e D}\operatorname{mean}\limits_{k \geq 0,\,t}\,\big\|\widetilde{\boldsymbol{\mu}}_{\theta,k,t} - \widetilde{\boldsymbol{\mu}}_{\mathrm{ref},k,t}\big\|_F^2$}
  \State AdamW step on $\theta$ to increase $\mathcal{J}$
\EndFor
\end{algorithmic}
\end{algorithm}

\begin{table}[t]
\centering
\caption{\textbf{Hyperparameters of the joint $24$-task
RL runs on RoboCasa.}
Action values are expressed in each policy's normalized
action units.
$^a$LoRA is applied only to the action expert.}
\label{tab:supp_hparams}
\footnotesize
\setlength{\tabcolsep}{4pt}
\begin{tabular}{@{}lcc@{}}
\toprule
 & \textbf{Cosmos Policy} & $\boldsymbol{\pi_{0.5}}$ \\
\midrule
\multicolumn{3}{@{}l}{\emph{Policy}} \\
Trainable parameters (LoRA)
  & 45.9M & 13.9M$^a$ \\
LoRA rank / $\alpha$
  & 32 / 64 & 32 / 64 \\
Denoising steps
  & 5 & 10 \\
Actions per chunk $H$
  & 32 & 10 \\
Executed actions $H_e$, RL / evaluation
  & 16 / 16 & 10 / 5 \\
\midrule
\multicolumn{3}{@{}l}{\emph{Exploration}} \\
Perturbed dimensions $|\mathcal A|$
  & 6 & 6 \\
Offset scale $\sigma$
  & 0.0375 & 0.0375 \\
Window length $L$ (decisions)
  & 3 & 5 \\
Candidate window starts $P$
  & 0--17 & 0--28 \\
Exploration rollouts per scene $G$
  & 16 & 16 \\
Discount $\gamma$ (per decision)
  & $0.998$ & $0.998^{10/16}$ \\
\midrule
\multicolumn{3}{@{}l}{\emph{Collection and optimization}} \\
New scenes per update $N$
  & 32 & 32 \\
New scenes per task and update (max.)
  & 4 & 4 \\
Optimizer
  & AdamW & AdamW \\
Learning rate
  & $10^{-4}$ & $10^{-4}$ \\
Weight decay / gradient clipping
  & 0 / 1.0 & 0 / 1.0 \\
Optimizer steps per update
  & 4 & 4 \\
Clipping range $\delta$
  & 0.03 & 0.03 \\
Reference penalty weight $\beta$
  & 0.22 & 0.22 \\
RL updates (selected checkpoint)
  & 96 (88) & 96 (96) \\
GPUs
  & 2 H100 & 2 H100 \\
\bottomrule
\end{tabular}
\end{table}

\subsection{Exploration-window prior}
\label{sec:supp_prior}

\begin{figure}[t]
\centering
\includegraphics[width=\columnwidth]
  {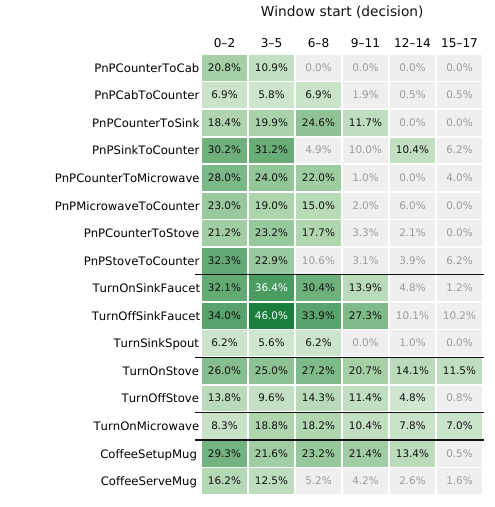}
\caption{\textbf{Exploration-window prior for the $24$-task
Cosmos Policy run.}
The figure shows the $16$ tasks with estimated rescue rates.
Each cell reports the percentage of successful perturbed
rollouts pooled over a bin of three candidate window starts,
using training scenes where the frozen base policy fails.
Green bins are retained for sampling; grey bins have rescue
rates below one third of the task's highest rate and are
excluded.}
\label{fig:supp_prior}
\end{figure}

For RoboCasa, we estimate the exploration-window prior
using bins of candidate starts.
For Cosmos Policy, starts from decision $0$ to $17$ are
divided into six bins of three consecutive decisions.
Using training scenes where the frozen base policy fails,
we collect $8$ perturbed rollouts per scene and candidate
start.
The rescue rate of a bin is the fraction of these rollouts
that succeed, pooled over its candidate starts.
\Cref{fig:supp_prior} reports the resulting rates for the
$16$ tasks with measured priors.

We exclude bins whose rescue rates are below one third
of the task's highest rate ($\kappa=1/3$).
Among the retained bins, we sample a bin with probability
proportional to its rescue rate, then sample a start
uniformly within that bin.
For each training scene, we condition the resulting
distribution over starts on the full window fitting within
the anchor rollout.
The prior remains fixed throughout RL training.

For the eight tasks with the highest base-policy success
rates (the four door tasks, the two drawer tasks,
TurnOffMicrowave, and CoffeePressButton) too few failures
are available to estimate rescue rates reliably.
We therefore use a uniform prior over the first nine
decisions, subject to the same window-fit constraint.

For $\pi_{0.5}$, we reuse the Cosmos Policy prior and map
the candidate starts from decisions $0$--$17$ to
$0$--$28$ to account for the different numbers of executed
actions per decision.

\section{Additional results on RoboCasa}
\label{sec:supp_robocasa}

This section provides additional results and analysis for \ours evaluation in RoboCasa benchmark. We show learning curves and per-task results for the multi-task training. We then compare with single-task training and provide implementation details
for the ablations and noise sensitivity analysis for $\pi_{0.5}$.

\subsection{Learning curves}
\label{sec:supp_curves}

\begin{figure*}[t]
\centering
\includegraphics[width=\textwidth]
  {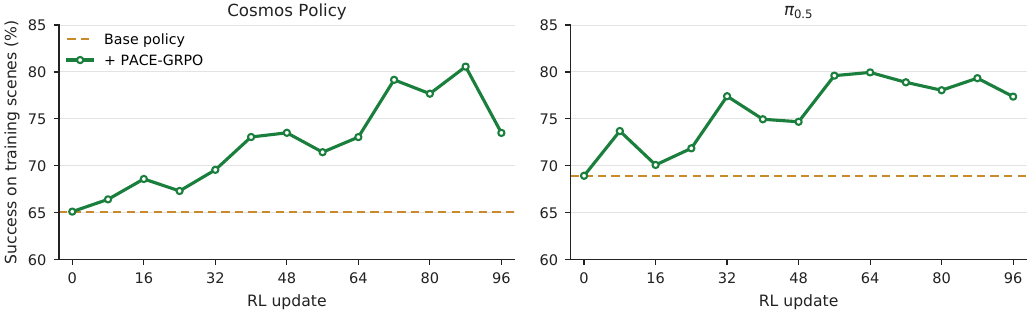}
\caption{\textbf{Learning curves of one adapter per policy
trained jointly on all $24$ RoboCasa tasks.}
Each point pools unperturbed anchor rollouts collected
during the preceding eight RL updates, computes success
separately for each task, and averages over the $24$ tasks.
The point at update $0$ and the dashed line show base-policy
success on training scenes.}
\label{fig:supp_curves}
\end{figure*}

\Cref{fig:supp_curves} shows training-scene success during
the two $24$-task runs.
At each RL update, we record success from the unperturbed
anchor rollout in each new training scene.
Since a single update may not cover all tasks, each point
pools the preceding eight updates, averaging first within
each task and then over the $24$ tasks.
The point at update $0$ reports base-policy success on
training scenes.
Cosmos Policy improves from $65.1\%$ to
$77.7$--$80.6\%$ between updates $72$ and $88$.
$\pi_{0.5}$ improves from $68.9\%$ to
$77.4$--$80.0\%$ from update $56$ onward, after a small
dip early in training.

\subsection{Per-task results.}\label{sec:supp_per_task_results}

\begin{figure*}[t]
\centering
\includegraphics[width=\textwidth]{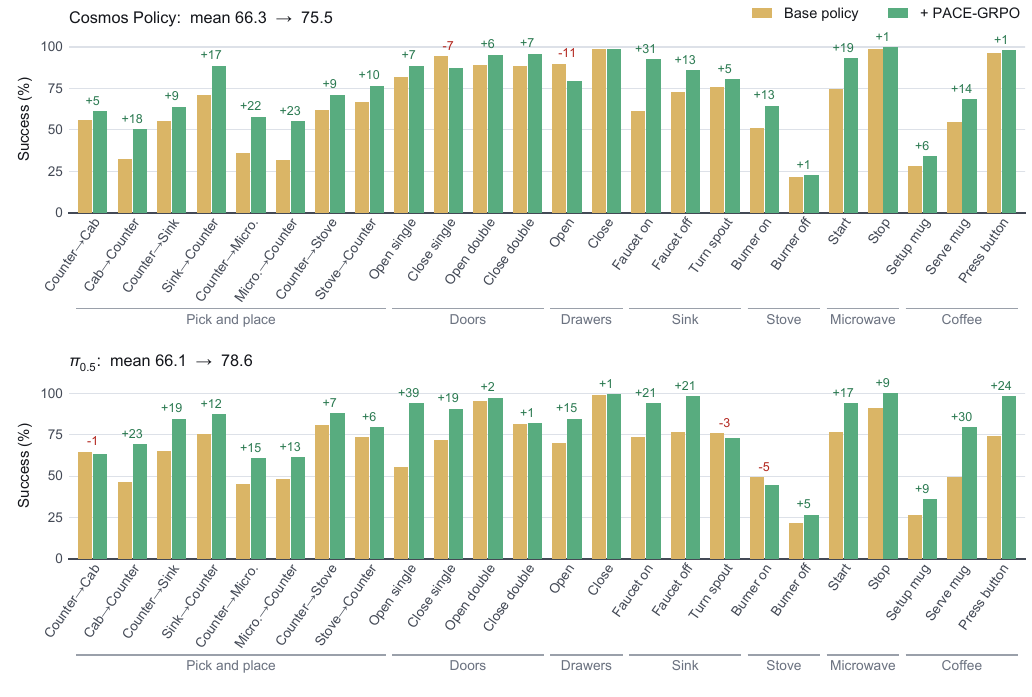}
\caption{\textbf{Per-task results of multi-task RL on all $24$ RoboCasa tasks.}
Success (\%) of the base policy and of the adapter trained jointly on all $24$ tasks, over $150$ test episodes per task ($50$ scenes $\times$ $3$ evaluation seeds).
Numbers above the bars give the change in percentage points.
Brackets group the tasks by family.}
\label{fig:mt24_pertask}
\end{figure*}

Figure~\ref{fig:mt24_pertask} reports success on each of the
$24$ tasks for both CosmosPolicy and $\pi_{0.5}$ before and after \ours training in the 24-tasks training setting corresponding to the results in \cref{tab:sota_robocasa24}. Both policies improve on $21$ tasks.
Cosmos Policy declines on two tasks and remains unchanged
on CloseDrawer, while $\pi_{0.5}$ declines on three tasks.
The largest gains reach $31.3$ percentage points for
Cosmos Policy and $38.7$ for $\pi_{0.5}$.
TurnOffStove and CoffeeSetupMug remain
difficult for both policies, with success below $40\%$
after RL.

\subsection{Single-task versus multi-task training}
\label{sec:supp_single}

\begin{figure*}[t]
\centering
\includegraphics[width=\textwidth]
  {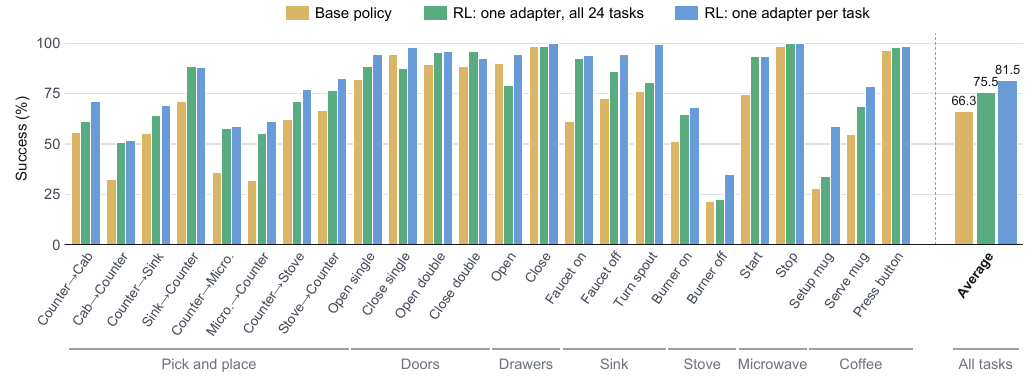}
\caption{\textbf{Per-task and overall results of single-task
and multi-task RL on Cosmos Policy.}
Success rates (\%) over $150$ test episodes per task
($50$ scenes $\times$ $3$ evaluation seeds).
Yellow: base policy.
Green: one adapter trained jointly on all $24$ tasks
(update $88$).
Blue: one adapter trained per task, using the checkpoint
selected for that task.
Brackets group tasks by family.
The final group reports mean success across all $24$ tasks.}
\label{fig:supp_single_pertask}
\end{figure*}

We compare the Cosmos Policy adapter trained jointly on
all $24$ tasks (\cref{sec:results_robocasa}) with adapters
trained separately, one per task.
For each single-task run, we select the checkpoint with
the highest success on the held-out set and evaluate it
over all three evaluation seeds.

\Cref{fig:supp_single_pertask} reports both per-task and
overall success.
Training one adapter per task reaches $81.5\%$ mean success,
compared with $75.5\%$ for the shared adapter and $66.3\%$
for the base policy.
The task-specific adapters outperform the base policy on
all $24$ tasks and the shared adapter on $20$.
The largest gains over the shared adapter occur on
CoffeeSetupMug, TurnSinkSpout, and OpenDrawer.
The two tasks on which the shared adapter falls below the
base policy, OpenDrawer and CloseSingleDoor, both improve
with task-specific adapters, suggesting some interference
between tasks in the shared adapter.

Training one adapter per task achieves the highest success,
but departs from our goal of improving a single generalist
policy. It requires $24$ task-specific adapters, each trained and selected independently, then stored and loaded for its corresponding task. Across the full training runs, these adapters use $371$k
rollouts and $1{,}084$ H100 GPU-hours, compared with around $50$k
rollouts and $182$ H100 GPU-hours for the shared adapter:
approximately seven times as many rollouts and six times
the training compute.

The shared adapter raises mean success by $9.2$ percentage
points with one adapter for all $24$ tasks and approximately
one sixth of the aggregate training compute.

\subsection{Ablation implementation details}
\label{sec:supp_ablations}

\noindent\textbf{Setup.}
This section specifies the variants evaluated in
\cref{tab:ablation} for Cosmos Policy and $\pi_{0.5}$
in the joint eight-task RoboCasa setting.
Within each base policy, variants use the same training
scenes, random seed, and optimization settings as \ours,
unless stated otherwise.
All variants are trained for $40$ RL updates.
Cosmos Policy executes $H_e=16$ actions per decision
during both training and evaluation.
$\pi_{0.5}$ executes $H_e=10$ actions during training
and $5$ during evaluation.
Each variant is evaluated on the same $50$ test scenes
per task for each of three evaluation seeds, totaling
$1{,}200$ episodes.

\noindent\textbf{In-chain perturbations.}
We replace the output-space offset with Gaussian
transitions at every denoising step within the exploration
window: five steps for Cosmos Policy and ten for
$\pi_{0.5}$.
For $\pi_{0.5}$, we use the Flow-GRPO noise schedule with
noise level $0.7$.
Each transition is scored by its mean Gaussian log-density
over the $H_e$ executed actions and all seven action
dimensions.
The transition scores and the associated rollout advantage
are used in the clipped policy objective.
Denoising outside the exploration window remains
deterministic.

\noindent\textbf{White noise.}
We replace the persistent offset with independent Gaussian
noise for every executed action and each of the six
end-effector action dimensions.
We set $\tau=\sigma\sqrt{H_e}$ to match the standard
deviation of the summed action perturbation within a
decision:
\[
  \sqrt{H_e}\,\tau = H_e\sigma.
\]
Each decision is scored by the mean Gaussian log-density
over its $H_e|\mathcal A|$ perturbed coordinates, using
variance $\tau^2$.

\noindent\textbf{Offset per chunk.}
We sample a new offset $\sigma\boldsymbol\epsilon$
independently at each decision within the exploration
window.
The offset is shared across the executed actions of that
chunk, but is no longer shared across decisions.
The window contains $L=3$ decisions for Cosmos Policy and
$L=5$ for $\pi_{0.5}$.

\begin{table*}[t]
\centering
\caption{\textbf{Sensitivity to an injected perturbation
in $\pi_{0.5}$.}
Each in-chain entry reports the median of $100q$ over
$640$ perturbations: four draws for one base-policy
decision in each of $160$ held-out scenes
($8$ tasks $\times$ $20$ scenes).
Step $k$ denotes injection before the $k$-th of ten
denoising steps.
The output-space column gives the reference value for
directly adding the perturbation to the generated actions.}
\label{tab:dilution_pi05}
\footnotesize
\setlength{\tabcolsep}{3.5pt}
\begin{tabular}{@{}lccccccccccc@{}}
\toprule
 & \multicolumn{10}{c}{\textbf{In-chain injection step}}
 & \textbf{Output} \\
\cmidrule(lr){2-11}
\textbf{Perturbation}
 & 1 & 2 & 3 & 4 & 5 & 6 & 7 & 8 & 9 & 10
 & \textbf{space} \\
\midrule
Constant offset
 & 10.97 & 12.15 & 13.99 & 15.95 & 18.69
 & 21.30 & 26.35 & 33.33 & 45.53 & 65.62
 & 100 \\
White noise
 & 3.50 & 4.05 & 4.33 & 4.98 & 6.27
 & 7.17 & 9.00 & 12.35 & 19.14 & 48.20
 & 100 \\
\bottomrule
\end{tabular}
\end{table*}

\noindent\textbf{Exploration timing.}
We apply perturbations and compute the training objective
over the first $20$ decisions for Cosmos Policy and the
first $32$ for $\pi_{0.5}$.
Both variants cover $320$ control steps, compared with
$48$ and $50$ control steps, respectively, in the standard
exploration windows.
The number of RL updates remains unchanged.

\subsection{Sensitivity to in-chain perturbations in $\pi_{0.5}$}
\label{sec:supp_sensitivity_pi05}

We extend the sensitivity analysis in \cref{sec:onestep}
to $\pi_{0.5}$.
For one base-policy decision in each of $160$ held-out
scenes ($8$ tasks $\times$ $20$ scenes), we inject either
a constant offset or white noise before a selected
denoising step and run the remaining steps deterministically.
We evaluate four perturbation draws per scene for each
perturbation type and injection step, giving $640$
measurements per table entry.
We compute the sensitivity $q$ defined in
\cref{sec:onestep} over the executed actions and the six
end-effector action dimensions.

\Cref{tab:dilution_pi05} shows that sensitivity increases
as perturbations are injected later in the denoising
process.
At the final step, median $100q$ reaches $65.62$ for
constant offsets and $48.20$ for white noise.
Both remain below the output-space reference of $100$,
but exceed the corresponding Cosmos Policy measurements,
which remain below $1$ at every denoising step
(\cref{sec:onestep}).
These measurements show weaker attenuation of in-chain
perturbations in $\pi_{0.5}$ than in Cosmos Policy.

\section{LIBERO-Plus simulation benchmark}
\label{sec:supp_libero}

\Cref{sec:libero} describes the benchmark and reports
results by perturbation dimension.
Here we specify the training-scene generation procedure,
validation protocol, and results by task suite.

\begin{table}[t]
\centering
\caption{\textbf{RL settings on LIBERO-Plus.}
Action values are expressed in each policy's normalized
units.
Test denotes benchmark evaluation.
Parentheses give the window-start ranges for the Long
suite; the other ranges apply to Spatial, Object, and Goal.}
\label{tab:libero_hparams}
\footnotesize
\setlength{\tabcolsep}{4pt}
\begin{tabular}{@{}lcc@{}}
\toprule
& \textbf{Cosmos Policy} & $\boldsymbol{\pi_{0.5}}$ \\
\midrule
Actions per chunk $H$
& 16 & 10 \\
Executed actions $H_e$, RL / test
& 16 / 16 & 10 / 5 \\
Offset scale $\sigma$
& 0.0375 & 0.0375 \\
Window length $L$ (decisions)
& 3 & 5 \\
Window starts $P$ (Long)
& 0--3 (0--7) & 0--6 (0--13) \\
Discount $\gamma$ (per decision)
& 0.998 & $0.998^{10/16}$ \\
\midrule
Clipping range $\delta$
& 0.03 & 0.03 \\
RL updates (selected checkpoint)
& 96 (80) & 96 (56) \\
GPUs
& 4 H100 & 4 H100 \\
\bottomrule
\end{tabular}
\end{table}

\noindent\textbf{Training-scene generation.}
We sample tasks uniformly and generate fresh scenes online.
We independently sample camera-viewpoint and robot-state
perturbations with probability $0.35$ each, language
perturbations with probability $0.30$, and lighting,
background, sensor-noise, object-displacement, and
distractor perturbations with probability $0.20$ each.
Combinations containing more than four selected
perturbations are redrawn.
Object displacement and distractors together constitute
the benchmark's layout dimension.
The parameters, assets, and instruction paraphrases used
for training are disjoint from those used in benchmark
evaluation.

\noindent\textbf{RL and validation settings.}
Each update collects one anchor and $16$ exploration
rollouts from each of $64$ new scenes, for a total of $1{,}088$
rollouts before group filtering.
Exploration perturbs only the six end-effector action
dimensions.
LoRA, denoising-step counts, and optimizer settings follow
\cref{tab:supp_hparams}; the remaining benchmark-specific settings are
listed in \cref{tab:libero_hparams}.

We train for $96$ updates and validate every eighth update
on $640$ scenes ($16$ per task), disjoint from training
and benchmark evaluation.
For the latter Cosmos Policy and $\pi_{0.5}$ executes $16$ and $5$ actions per chunk respectively.
The checkpoints with the highest validation success are
update $80$ for Cosmos Policy and update $56$ for
$\pi_{0.5}$.

\noindent\textbf{Results by task suite.}
\Cref{tab:libero_suite} groups the benchmark evaluation
episodes by task suite.
Success increases in all four suites for both policies.
The ``All'' row pools all benchmark episodes, matching
the aggregate results in \cref{tab:libero_axis}.

\begin{table}[t]
\centering
\caption{\textbf{LIBERO-Plus results by task suite.}
Success rates (\%) before (Base) and after RL with \ours.
Each suite row pools its evaluation episodes; ``All''
pools all $10{,}030$ benchmark episodes.
$\Delta$: change in percentage points, computed before
rounding.}
\label{tab:libero_suite}
\footnotesize
\setlength{\tabcolsep}{3pt}
\resizebox{\linewidth}{!}{%
\begin{tabular}{@{}lcccccc@{}}
\toprule
& \multicolumn{3}{c}{\textbf{Cosmos Policy}}
& \multicolumn{3}{c}{$\boldsymbol{\pi_{0.5}}$} \\
\cmidrule(lr){2-4} \cmidrule(l){5-7}
\textbf{Suite}
& Base & + \ours & $\Delta$
& Base & + \ours & $\Delta$ \\
\midrule
Spatial
& 88.8 & 93.8 & $+5.0$ & 92.0 & 94.3 & $+2.3$ \\
Object
& 87.3 & 93.9 & $+6.7$ & 90.6 & 92.6 & $+2.0$ \\
Goal
& 70.1 & 80.0 & $+9.9$ & 80.6 & 82.3 & $+1.7$ \\
Long
& 80.1 & 89.2 & $+9.1$ & 78.2 & 85.7 & $+7.5$ \\
\midrule
\textbf{All}
& 81.4 & \textbf{89.1} & $+7.7$
& 85.2 & \textbf{88.6} & $+3.4$ \\
\bottomrule
\end{tabular}%
}
\end{table}

\begin{figure*}[t]
\centering
\includegraphics[width=\textwidth]
  {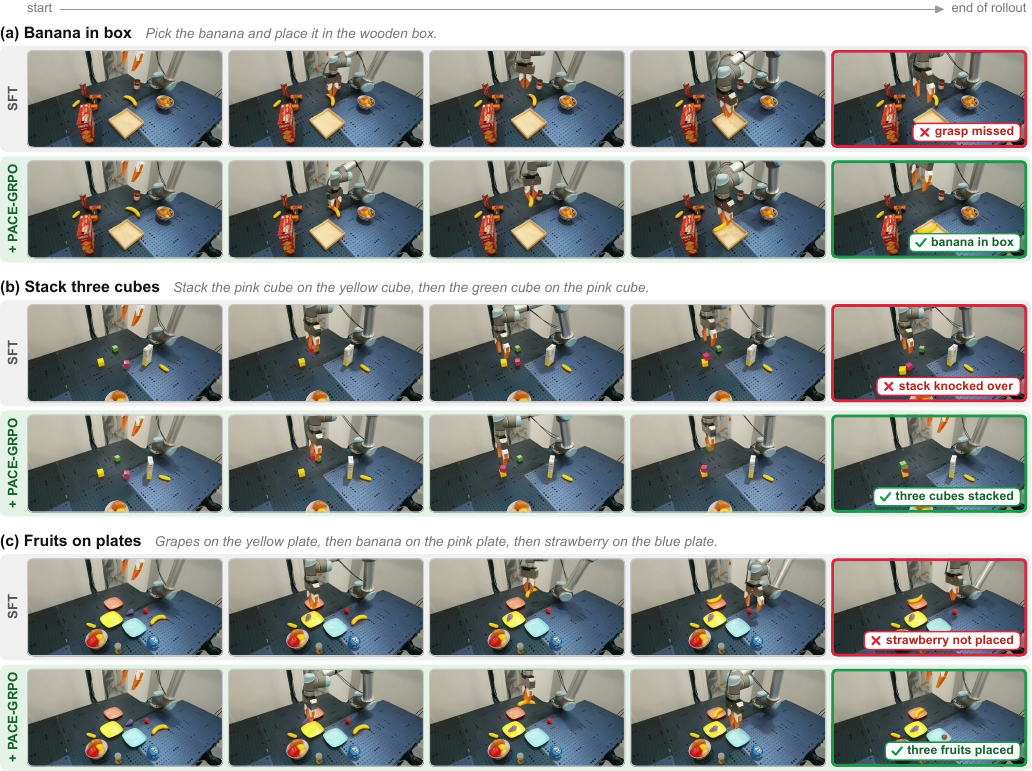}
\caption{\textbf{Real-robot rollouts before and after RL.}
For each task, we show an SFT failure and a successful
rollout after \ours using Cosmos Policy.
Each row contains five frames in temporal order.
All RL training takes place in simulation.}
\label{fig:supp_real_success}
\end{figure*}

\section{DexSuite training and per-task results}
\label{sec:supp_dexsuite}

\begin{figure*}[t]
\centering
\includegraphics[width=\textwidth]
  {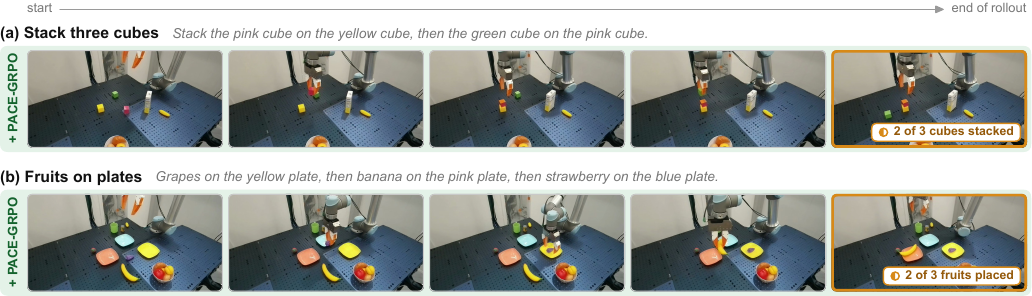}
\caption{\textbf{Partial completion after RL.}
Cosmos Policy stacks two cubes or places two fruits
without completing the full task.
Each row shows five frames from an adapted-policy
rollout in temporal order.}
\label{fig:supp_real_partial}
\end{figure*}

\noindent\textbf{Training.}
  We use the joint nine-task Allegro setting described in
  \cref{sec:dexsuite}.
  Each of the $80$ RL iterations samples $36$ scenes,
  collecting one anchor and $16$ exploration rollouts
  per scene.
  This gives $612$ rollouts per iteration and $48{,}960$
  over the full run before group filtering.
  Offsets perturb the seven arm action dimensions and the
  $16$ hand joint targets.
  \Cref{tab:dexsuite_hparams} lists the training settings. LoRA and optimizer settings follow \cref{tab:supp_hparams}.

  \begin{table}[h]
  \centering
  \caption{\textbf{RL settings on DexSuite.}
  The offset scale is relative to half the 1st--99th percentile
  range of each action dimension in the demonstrations.
  The window-start range is the widest over tasks.}
  \label{tab:dexsuite_hparams}
  \footnotesize
  \setlength{\tabcolsep}{4pt}
  \begin{tabular}{@{}lcc@{}}
  \toprule
  & \textbf{Cosmos Policy} & $\boldsymbol{\pi_{0.5}}$ \\
  \midrule
  Actions per chunk $H$
  & 16 & 50 \\
  Executed actions $H_e$, RL / test
  & 8 / 8 & 8 / 8 \\
  Perturbed dimensions $|\mathcal A|$ (arm + hand)
  & 7 + 16 & 7 + 16 \\
  Offset scale $\sigma$
  & 0.0375 & 0.0375 \\
  Window length $L$ (decisions)
  & 3 & 3 \\
  Window starts $P$
  & 0--15 & 0--24 \\
  Discount $\gamma$ (per decision)
  & 0.998 & 0.998 \\
  \midrule
  Clipping range $\delta$
  & 0.03 & 0.03 \\
  RL updates
  & 80 & 80 \\
  GPUs
  & 4 MI250X & 4 MI250X \\
  \bottomrule
  \end{tabular}
  \end{table}

\noindent\textbf{Evaluation.}
We evaluate the final checkpoint at iteration $80$.
Each base and adapted policy is evaluated on $50$ scenes
per task for each of three evaluation seeds, giving
$150$ episodes per task and $1{,}350$ per checkpoint.
Overall success is the mean of the nine task success rates.

\begin{table}[h]
\centering
\caption{\textbf{Per-task DexSuite results.}
Success rates (\%) on the nine Allegro tasks before
(Base) and after RL with \ours.
Each entry uses $150$ evaluation episodes.
$\Delta$: change in percentage points, computed before
rounding.
The final row reports average success across the nine tasks.}
\label{tab:dexsuite_tasks}
\footnotesize
\setlength{\tabcolsep}{3pt}
\resizebox{\columnwidth}{!}{%
\begin{tabular}{@{}lcccccc@{}}
\toprule
& \multicolumn{3}{c}{\textbf{Cosmos Policy}}
& \multicolumn{3}{c}{$\boldsymbol{\pi_{0.5}}$} \\
\cmidrule(lr){2-4} \cmidrule(l){5-7}
\textbf{Task}
& Base & + \ours & $\Delta$
& Base & + \ours & $\Delta$ \\
\midrule
Reach
& 94.0 & 98.0 & $+4.0$
& 81.3 & 95.3 & $+14.0$ \\
Pick and place
& 79.3 & 97.3 & $+18.0$
& 67.3 & 85.3 & $+18.0$ \\
Mug
& 81.3 & 94.7 & $+13.3$
& 76.0 & 86.7 & $+10.7$ \\
Fruit
& 82.0 & 94.7 & $+12.7$
& 63.3 & 65.3 & $+2.0$ \\
Pan
& 83.3 & 94.7 & $+11.3$
& 76.0 & 100.0 & $+24.0$ \\
Push
& 42.0 & 92.7 & $+50.7$
& 63.3 & 72.0 & $+8.7$ \\
Lift
& 73.3 & 92.0 & $+18.7$
& 72.0 & 76.7 & $+4.7$ \\
Stack
& 24.0 & 44.7 & $+20.7$
& 2.0 & 2.7 & $+0.7$ \\
Drill
& 39.3 & 37.3 & $-2.0$
& 22.7 & 60.7 & $+38.0$ \\
\midrule
\textbf{Mean}
& 66.5 & \textbf{82.9} & $+16.4$
& 58.2 & \textbf{71.6} & $+13.4$ \\
\bottomrule
\end{tabular}%
}
\end{table}

\noindent\textbf{Per-task results.}
\Cref{tab:dexsuite_tasks} shows higher observed success
on all nine tasks for $\pi_{0.5}$ and on eight tasks for
Cosmos Policy.
$\pi_{0.5}$ improves most on Drill and Pan, while Cosmos
Policy improves most on Push and Stack.
Drill success increases for $\pi_{0.5}$ but decreases
slightly for Cosmos Policy.
Conversely, Cosmos Policy improves on Stack, while
$\pi_{0.5}$ remains at a low success rate of $2.7\%$.

\noindent\textbf{Computation.}
Each run uses four AMD Instinct MI250X GPUs
(eight compute dies with $64$\,GB of memory each),
a $64$-core AMD EPYC 7A53 CPU, and $512$\,GiB of host memory.
The training time is $57$ hours for
Cosmos Policy and $14.5$ hours for
$\pi_{0.5}$.

\section{Real-robot experiments}
\label{sec:supp_real}

\subsection{Training setup in simulation}

We use the hardware, digital twins, SFT initializations,
and six-stage training procedure described in
\cref{sec:real}.
Each simulation episode has a $30$\,s budget for one
grasp-and-place stage.
For later stages, earlier placements are completed at
initialization, and the arm starts from a release pose
recorded in the demonstrations.

Each update samples $48$ new scenes with randomized object
poses and distractors, collecting one anchor and $16$
exploration rollouts per scene.
Offsets perturb only the six arm joints.
\Cref{tab:supp_real_hparams} lists the training settings.
Checkpoint selection and real-robot evaluation follow
the protocol in \cref{sec:real}.

\begin{table}[h]
\centering
\caption{\textbf{RL settings for the real-robot policies.}
Offset scales are expressed in each policy's normalized
action units.
Executed chunk lengths are unchanged between RL and
real-robot evaluation.}
\label{tab:supp_real_hparams}
\footnotesize
\setlength{\tabcolsep}{4pt}
\begin{tabular*}{\columnwidth}
  {@{\extracolsep{\fill}}lcc@{}}
\toprule
& \textbf{Cosmos Policy} & $\boldsymbol{\pi_{0.5}}$ \\
\midrule
LoRA rank / $\alpha$
& 32 / 64 & 32 / 64 \\
Executed actions $H_e$
& 32 & 50 \\
Window length $L$ (decisions)
& 3 & 2 \\
Offset scale $\sigma$
& 0.0375 & 0.0375 \\
Discount $\gamma$ (per decision)
& 0.998 & 0.998 \\
\midrule
Learning rate
& $10^{-4}$ & $10^{-4}$ \\
Clipping range $\delta$
& 0.03 & 0.03 \\
Optimizer steps per update
& 4 & 4 \\
RL updates
& 40 & 40 \\
\bottomrule
\end{tabular*}
\end{table}

\noindent\textbf{Computation.}
Each run uses one node with four AMD Instinct MI250X GPUs
(eight compute dies with $64$\,GB of memory each),
a $64$-core AMD EPYC 7A53 CPU, and $512$\,GiB of host memory.
Over $40$ updates, each run collects $32{,}640$ rollouts.
The summed RL iteration time is $22.3$\,h for Cosmos
Policy and $7.3$\,h for $\pi_{0.5}$.

\subsection{Qualitative real-robot results}

\noindent\textbf{Complete successes.}
\Cref{fig:supp_real_success} shows one SFT/RL comparison
per task using Cosmos Policy.
The adapted policy completes each task in the illustrated
rollouts.
In the corresponding SFT examples, the banana grasp fails,
the cube stack is knocked over, and the strawberry remains
unplaced.

\noindent\textbf{Partial successes.}
\Cref{fig:supp_real_partial} shows two incomplete Cosmos
Policy rollouts after RL.
In the stacking example, two cubes remain stacked while
the third is left on the table.
In the fruit example, the grapes and banana reach their
plates, but the strawberry remains unplaced.
Both receive partial credit in the task-completion metric
but do not count as full-task successes.

\end{document}